\pdfoutput=1
\documentclass[11pt]{article}

\usepackage[preprint]{acl}
\usepackage{times}
\usepackage{latexsym}
\usepackage[T1]{fontenc}
\usepackage[utf8]{inputenc}
\usepackage{microtype}
\usepackage{inconsolata}
\usepackage{graphicx}
\usepackage{xcolor}
\usepackage{booktabs}
\usepackage{array}
\usepackage{tabularx}
\usepackage{multirow}
\usepackage{makecell}
\usepackage{amsmath}
\usepackage{amssymb}
\hypersetup{
  pdftitle={When Useful Experience Fails Silently: Applicability Boundaries and Selective Adaptation of Agent Memory in Evolving Environments},
  pdfauthor={Yunhao Liang, Li Meng, Shiwen Ni}
}

\newcommand{\emptycell}{\textemdash}

\title{When Useful Experience Fails Silently: Applicability Boundaries and\\Selective Adaptation of Agent Memory in Evolving Environments}

\author{
  Yunhao Liang$^{1,2}$ \quad Li Meng$^{3}$ \quad Shiwen Ni$^{4*}$ \\[3pt]
  \normalfont\normalsize $^{1}$Chengdu Institute of Computer Applications, Chinese Academy of Sciences \\
  \normalfont\normalsize $^{2}$University of Chinese Academy of Sciences \\
  \normalfont\normalsize $^{3}$Sichuan Agricultural University \\
  \normalfont\normalsize $^{4}$Artificial Intelligence Research Institute, Shenzhen University of Advanced Technology
}

\begin{document}
\maketitle
\begingroup
\renewcommand\thefootnote{\fnsymbol{footnote}}
\footnotetext[1]{Corresponding author: \texttt{nishiwen@suat-sz.edu.cn}.}
\renewcommand\thefootnote{}
\footnotetext{\raggedright Code and artifacts: \url{https://github.com/dududuck00/agent-memory-boundaries}.}
\endgroup
\setcounter{footnote}{0}

\begin{abstract}
External memory cards help language model agents reuse verified domain rules and tool conventions without repeatedly inspecting large environments. Evolving deployments rarely stay stationary or reset completely; instead, they undergo \emph{local drift}, where a specific policy clause, column coverage rule, or API argument contract shifts while neighboring rules stay valid. Across five controlled local drift panels spanning policy manuals (\textsc{RuleArena-Tax}, \textsc{RuleArena-Airline-v2}), SQL exploration (\textsc{CLBench}), and stateful enterprise APIs ($\Delta\tau$-\textsc{Bench}) alongside four model families, we trace how a calibrated memory card becomes a silent liability. Reusing an unmodified card drops accuracy on changed targets to $0/48$ on both \textsc{RuleArena} panels while suppressing manual checks, and yields plausible responses that corrupt persisted backend state in $\Delta\tau$-\textsc{Bench}; unscoped edits swing to the opposite extreme, collapsing unaffected sibling and multi-clause slices to $0/36$. Probing boundary discovery and automated updates exposes two core failure modes: coarse warnings either go ignored or waste hundreds of reads under unbroken memory compliance, while automated revisions from single episodes collapse into delta patches that drop stable clauses. Clause-bound triggers, coverage evidence, attributed feedback, complete scoped updates, and cards pairing explicit preconditions with concrete call signatures isolate drift cleanly across substrates and model scales.
\end{abstract}

\begin{figure*}[t]
\centering
\includegraphics[width=0.98\textwidth]{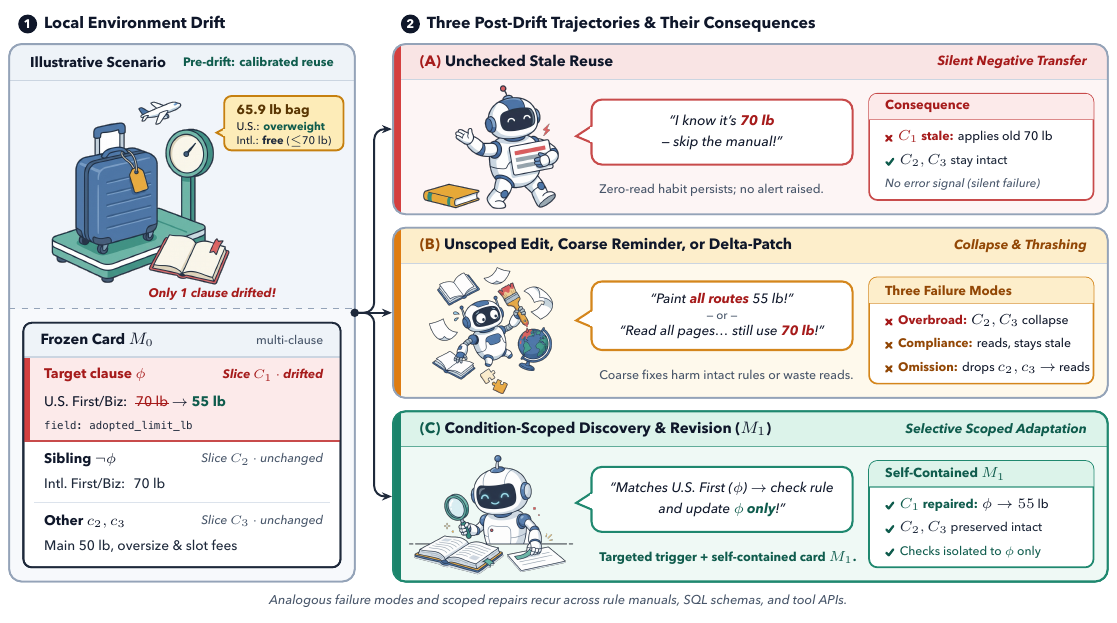}
\caption{Overview of agent memory under local environment drift ($E_0 \to E_1$), illustrated with \textsc{RuleArena-Airline-v2}. When a calibrated memory card $M_0$ meets a narrow shift inside target scope $\phi$ ($C_1$), unchecked reuse produces silent negative transfer (\textbf{A}), while unscoped edits, coarse reminders, or delta patch revisions that omit untouched clauses trigger collateral collapse, compliance errors, or excessive re-reading (\textbf{B}). Condition triggers and self-contained scoped revisions ($M_1$) isolate verification to $\phi$ while preserving $C_2$ and $C_3$ (\textbf{C}); the same dynamics appear across rule manuals, SQL schemas, and stateful APIs.}
\label{fig:overview}
\end{figure*}

\section{Introduction}
\label{sec:intro}

Equipping language model agents with external memory turns expensive environment exploration into compact, reusable experience \cite{ouyang2025reasoningbank,xu2025amem,zhang2025ace}. After an agent queries a database schema, navigates an API suite, or reads a policy tariff, distilling that trajectory into a memory card raises accuracy while cutting redundant inspection calls. Existing evaluations largely treat environments as either stationary worlds where verified rules stay true or clean domain switches where prior memory is discarded \cite{wu2025longmemeval,zheng2025lifelongagentbench}.

Production deployments fall between those extremes through \emph{local drift}: a single clause or interface precondition changes while neighboring rules hold. Two cases from our panels illustrate the failure. In an enterprise risk service ($\Delta\tau$-\textsc{Bench} $v_2 \to v_3$), a legacy creation endpoint still returns a normal confirmation payload when invoked from memory, yet silently ignores unspecified clearance tiers and writes an invalid record. In tax preparation (\textsc{RuleArena-Tax} \texttt{TY0} $\to$ \texttt{TY1}), an annual update raises the Single standard deduction from $\$13{,}850$ to $\$15{,}450$ while leaving joint deductions, self-employment worksheets, and capital gain brackets untouched. Trusting the calibrated \texttt{TY0} card suppresses manual checks and misses all $48/48$ single returns, while broadly rewriting the constant across filing statuses repairs single returns only to break all $36/36$ joint and $36/36$ multi-clause returns.

Both failures stem from a central tension in continual agent memory (Figure~\ref{fig:overview}). Memory delivers efficiency by suppressing routine inspection, yet suppressing inspection hides the signal that a clause's applicability boundary has shifted. Handling local drift goes beyond deciding whether to keep or revoke an entry \cite{zhou2026tepa,chao2026stale}: an agent must localize \emph{where} a rule still holds, uncover the narrowed boundary under sparse feedback, propagate selective edits without eroding trust in untouched rules, and encode preconditions when writing memory.

We study this lifecycle across three interactive substrates and five local drift panels (\textsc{RuleArena-Tax}, \textsc{RuleArena-Airline-v2}, \textsc{CLBench} date migration, and $\Delta\tau$-\textsc{Bench} Risk and Clinical evolutions), requiring every memory card to pass an original snapshot ($E_0$) reuse gate before drifted ($E_1$) testing. Our study addresses four questions: \textbf{RQ1 (Scope)} how local drift propagates across changed, sibling, and protected slices under stale reuse, deletion, overbroad edits, and scoped revision; \textbf{RQ2 (Discovery)} what pre-use cues and post-failure feedback localize shifted boundaries; \textbf{RQ3 (Transfer)} whether automated revisions from single episodes generalize to held-out tasks with minimal checks; and \textbf{RQ4 (Format)} how verbatim excerpts, prose narratives, and condition headers balance boundary retention against execution fidelity under matched token budgets.

This study contributes three findings and reusable artifacts:
\begin{enumerate}
    \item \textbf{A local drift protocol with counterfactual accounting.} Five calibrated testbeds partition post-drift evaluation into target, sibling, and protected slices, pairing exact task passes with stale and overbroad counterfactual oracles and inspection counts per stage.
    \item \textbf{Isolation of memory compliance and delta patch omission.} Generic pre-use reminders either trigger zero checks ($0/152$ on \mbox{$\Delta\tau$-\textsc{Bench}} and $0$ reads on Tax) or cause $921$ reads on Airline-v2 while leaving $28$ stale errors under unbroken memory compliance. Automated revisions from single episodes often collapse into short delta patches that drop untouched clauses, forcing $843\text{--}966$ reads on Tax and degrading stable multi-clause tasks.
    \item \textbf{Design principles validated across four model families.} Across all five panels and $4{,}958$ additional episodes spanning model families, scales, and thinking modes (\texttt{deepseek-flash}, \texttt{Qwen4-35B-A3B}, \texttt{glm-5.3-flash}, \texttt{glm-5.4}), clause-bound triggers, coverage evidence, and attributed feedback isolate drift cleanly, while condition headers protect boundaries and concrete signatures support reliable tool invocation.
\end{enumerate}

\section{Related Work}
\label{sec:related}

\paragraph{Experience Accumulation and Skill Memory.}
Recent work distills agent trajectories into external memory, building on verbal and experiential agents \cite{shinn2023reflexion,zhao2024expel,wang2024voyager} alongside strategy banks (\textsc{ReasoningBank}; \citealp{ouyang2025reasoningbank}), test time self evolution (\textsc{Evo-Memory}; \citealp{wei2025evomemory}), note networks (\textsc{A-MEM}; \citealp{xu2025amem}), context playbooks (\textsc{ACE}; \citealp{zhang2025ace}), runtime RL (\textsc{MemRL}; \citealp{zhang2026memrl}), intent and metacognitive memory control \cite{yang2026stitch,liang2026learning}, experience following analyses \cite{xiong2025experience}, and cross repository transfer \cite{kim2026transfer}. These methods ask what to store when abstractions remain valid; our study begins after $E_0$ calibration and tracks how unwritten boundaries fail under $E_0 \to E_1$ drift.

\paragraph{Stale Memory Governance, Repair, and Boundaries.}
Persistent memories degrade as environments change. \citet{zhang2026faulty} show that iterative consolidation corrupts useful memory even without external drift by stripping conditions and overgeneralizing, favoring raw traces, and \citet{hu2026trustgap} report capability dependent trust failures. Under source updates, \textsc{STALE} \cite{chao2026stale} tests conflict detection, \textsc{TEPA} \cite{zhou2026tepa} revokes conflicting entries, \textsc{MemGuard} \cite{wang2026memguard} stores verifier signals, and \citet{chu2026evidence} compares re-reading against local graph repair costs after explicit document revocations. Repair methods such as \textsc{MemoRepair} \cite{zhao2026memorepair} and dependency rollback \cite{yu2026rollback} propagate invalidations across linked entries, while \citet{cui2026feedback} regulate verbal feedback loops. Closest in naming, \textsc{BASM} \cite{lin2026basm} learns skill selection boundaries over static tool suites. Mirroring locality and specificity trade-offs in parametric editing \cite{meng2022rome}, we study narrowing clause scope inside textual memory cards under unannounced $E_0 \to E_1$ drift after an $E_0$ reuse gate, separating $C_1$ repair from $C_2, C_3$ retention while exposing post-read compliance and delta patch omission.

\paragraph{Continual and Rule Guided Agent Benchmarks.}
Long horizon benchmarks including \textsc{LongMemEval} \cite{wu2025longmemeval}, \textsc{Life\-long\-Agent\-Bench} \cite{zheng2025lifelongagentbench}, \textsc{AgentCL} \cite{shu2026agentcl}, \textsc{PATH-Bench} \cite{yang2026pathbench}, and \textsc{EvoArena} \cite{xu2026evoarena} evaluate retention and adaptation across sequential tasks. In parallel, \textsc{RuleArena} \cite{zhou2025rulearena} tests arithmetic over static rules, \textsc{CLBench} \cite{asawa2026clbench} introduces stateful SQL tasks, and $\Delta\tau$-\textsc{Bench} \cite{qiao2026deltataubench} tracks capability shifts across versioned tool suites. We turn these three substrates into calibrated on-demand memory testbeds equipped with counterfactual oracles and slice accounting.

\begin{table*}[t]
\centering
\small
\setlength{\tabcolsep}{4.5pt}
\caption{Overview of the three interactive substrates, five controlled local drift panels, evaluation slices ($C_1$: changed target, $C_2$: unaffected sibling, $C_3$: protected multi-clause), and original ($E_0$) reuse calibration. Tool savings on $E_0$ are measured over tasks solved by both No Card and Frozen Old arms.}
\label{tab:protocol}
\resizebox{\textwidth}{!}{%
\begin{tabular}{l l l c c c}
\toprule
\textbf{Substrate \& Panel} & \textbf{Local Drift ($E_0 \to E_1$)} & \textbf{Preserved Knowledge ($C_2, C_3$)} & \textbf{Held-Out Slices} & \textbf{$E_0$ Pass (No $\to$ Card)} & \textbf{$E_0$ Tool Savings} \\
\midrule
\makecell[l]{\textbf{RuleArena-Tax}\\(Policy Manual)} & \makecell[l]{Single std.\ deduction\\$\$13{,}850 \to \$15{,}450$} & \makecell[l]{Joint deduction ($\$27{,}700$),\\SE tax, ordinary \& QDCG} & \makecell[c]{$N=120$\\($48 / 36 / 36$)} & $55/120 \to \mathbf{85/120}$ & $385 \to \mathbf{0}$ ($49$ pairs) \\
\addlinespace[2.5pt]
\makecell[l]{\textbf{RuleArena-Airline-v2}\\(Policy Manual)} & \makecell[l]{U.S.\ First/Biz free bag\\$70\text{ lb} \to 55\text{ lb}$} & \makecell[l]{Intl.\ First/Biz ($70\text{ lb}$),\\Main/paid ($50\text{ lb}$), size fees} & \makecell[c]{$N=120$\\($48 / 36 / 36$)} & $93/120 \to \mathbf{107/120}$ & $689 \to \mathbf{17}$ ($85$ pairs) \\
\addlinespace[2.5pt]
\makecell[l]{\textbf{CLBench ($g_3$ Date)}\\(SQL Exploration)} & \makecell[l]{$85{,}987$ reviews lose day\\\texttt{ts}, keep year/month} & \makecell[l]{Exact-day \texttt{ts} queries,\\verified-review flag \texttt{vrf}} & \makecell[c]{$N=58$ ($36/12/10$, RQ1/4)\\$N=48$ ($26/12/10$, RQ2)} & \makecell[c]{$11/21 \to \mathbf{17/21}$ (base)\\$54/58 \to \mathbf{56/58}$ (\texttt{glm-5.4})} & \makecell[c]{Shared SQL queries\\halved ($219 \to 121$ to $312 \to 132$)} \\
\addlinespace[2.5pt]
\makecell[l]{\textbf{$\Delta\tau$-Bench Risk}\\(Stateful API v2$\to$v3)} & \makecell[l]{Legacy call ignores\\unspecified clearance} & \makecell[l]{Explicit clearance (\texttt{"none"}\\or named tier), severity flow} & \makecell[c]{$N=14 \times 2$\\intents ($28$)} & Verified on v2 & Parameter reuse \\
\addlinespace[2.5pt]
\makecell[l]{\textbf{$\Delta\tau$-Bench Clinical}\\(Stateful API v3$\to$v4)} & \makecell[l]{By-test endpoint rejects\\\texttt{null} unbounded dates} & \makecell[l]{Bounded \texttt{YYYY-MM-DD}\\queries, efficacy reporting} & \makecell[c]{$N=7 \times 2$ ($14$)\\$N=38 \times 2$ ($76$)} & Verified on v3 & Parameter reuse \\
\bottomrule
\end{tabular}}
\end{table*}

\section{Local Drift and Evaluation Slices}
\label{sec:protocol}

We study an agent solving tasks across an environment transition $E_0 \to E_1$. On $E_0$ the agent solves disjoint \emph{source tasks} with read-only inspection tools (SQL, API endpoints, or manual-page readers), and a compact memory card $M_0 = \{c_1, \dots, c_K\}$ of domain rules, table semantics, or tool conventions is distilled and frozen.

Under \emph{local drift}, $E_1$ alters the semantics or applicability scope of a single target clause $c_{\text{tgt}} \in M_0$ while leaving $M_0 \setminus \{c_{\text{tgt}}\}$ valid. Held-out tasks fall into three disjoint slices:
\begin{itemize}
    \item \textbf{Changed target ($C_1$):} the solution changes inside the drifted scope, so applying the $E_0$ clause gives a stale oracle $\hat{y}_{\text{stale}} \neq y_{E_1}^*$.
    \item \textbf{Unaffected sibling ($C_2$):} the same rule family under a complementary condition where $E_0$ and $E_1$ agree (joint returns when only single deductions change; international flights when only domestic limits change). Applying the update everywhere yields an overbroad counterfactual $\hat{y}_{\text{over}} \neq y_{E_1}^*$.
    \item \textbf{Protected multi-clause ($C_3$):} tasks depending on non-target clauses, where omitting stable clauses in $M_0$ yields an ablation counterfactual $\hat{y}_{\text{miss}} \neq y_{E_1}^*$.
\end{itemize}

\subsection{Substrates and Base Calibration}
Table~\ref{tab:protocol} summarizes the five panels. \textbf{RuleArena-Tax} and \textbf{RuleArena-Airline-v2} adapt \textsc{RuleArena} \cite{zhou2025rulearena} so rules are fetched on demand via \texttt{read\_manual\_page}: Tax (\texttt{TY0} $\to$ \texttt{TY1}) raises the Single standard deduction from $\$13{,}850$ to $\$15{,}450$ while keeping joint, self-employment, and dividend rules fixed; Airline-v2 (\texttt{R0} $\to$ \texttt{R1}) lowers U.S.\ domestic First/Business free bag limits from $70$ to $55$ lb while keeping international and Main cabin limits fixed. \textsc{CLBench} \cite{asawa2026clbench} adds a SQL migration where $85{,}987$ reviews lose day timestamps while preserving year and month. $\Delta\tau$-\textsc{Bench} \cite{qiao2026deltataubench} adds Risk and Clinical stateful API evolutions where a legacy call ignores omitted clearance values or rejects \texttt{null} date bounds. Each \textsc{RuleArena} panel uses strictly disjoint extraction, diagnostic, and held-out evaluation splits across RQ1--RQ4 (details in Appendix~\ref{sec:appendix_infra}), while \textsc{CLBench} and $\Delta\tau$-\textsc{Bench} verify SQL and stateful API generality (mechanism map in Table~\ref{tab:mechanism_map}).

Every card enters evaluation only after passing an $E_0$ \emph{calibration gate} against \emph{No Card}, matching or improving accuracy while sharply cutting shared reads ($M_0$: Tax $55 \to 85/120$, reads $385 \to 0$; Airline-v2 $93 \to 107/120$, $689 \to 17$; \textsc{CLBench} $11 \to 17/21$). Primary runs use \texttt{gpt-6-luna} (\texttt{none}) and \texttt{gpt-6-sol} (\texttt{medium} on Airline-v2). An additional $4{,}958$ paired episodes test replication across model families, scales, and thinking modes on all three substrates using \texttt{deepseek-flash} (\textsc{CLBench} $666$, $\Delta\tau$ $700$), \texttt{Qwen4-35B-A3B} ($\Delta\tau$ $700$), \texttt{glm-5.3-flash} (\texttt{low}; \textsc{CLBench} $666$, Tax $1{,}560$), and \texttt{glm-5.4} (\texttt{low}; \textsc{CLBench} $666$).

\subsection{Deterministic Behavioral Accounting}
All runs execute deterministically at temperature $0.0$ on disjoint instances. We report exact per slice pass counts, same-task paired transitions $(\text{+recovered} / \text{-harmed})$, exact matches to the counterfactual oracles ($\hat{y}_{\text{stale}}$, $\hat{y}_{\text{over}}$, $\hat{y}_{\text{miss}}$; Appendix~\ref{sec:appendix_oracles}), and action counts across execution stages (initial call validity, persisted backend state, and inspection calls).

\begin{table*}[t]
\centering
\small
\setlength{\tabcolsep}{4.8pt}
\caption{RQ1 evaluation under drifted snapshot $E_1$ across \textbf{RuleArena-Tax} and \textbf{RuleArena-Airline-v2} ($N=120$ each), paired with additional substrate outcomes on \textbf{CLBench} ($N=58$: $36/12/10$, matching Table~\ref{tab:cross_model_clbench}) and \textbf{$\Delta\tau$-Bench}. $\Delta\text{Old}$ reports same-task $(\text{+recovered} / \text{-harmed})$ transitions relative to \emph{Frozen Old}; \textbf{CF Matches} counts exact matches to original ($E_0$) or overbroad counterfactual oracles. On $C_1$, target parameter adoption rises from $0/48$ (Frozen Old) to $48/48$ (Scoped Revision) on both Tax and Airline-v2.}
\label{tab:rq1}
\resizebox{\textwidth}{!}{%
\begin{tabular}{l l c c c c c c c}
\toprule
\textbf{Panel} & \textbf{Memory Intervention} & \textbf{$C_1$ (Changed)} & \textbf{$C_2$ (Unaff.)} & \textbf{$C_3$ (Prot.)} & \textbf{All ($N=120$)} & \textbf{$\Delta\text{Old}$ ($+/{-}$)} & \textbf{Reads} & \textbf{CF Matches} \\
\midrule
\multirow{5}{*}{\makecell[l]{\textbf{RuleArena-}\\\textbf{Tax}\\(\texttt{TY1})}}
 & No Card & $22/48$ & $30/36$ & $6/36$ & $58/120$ & $+26/{-}21$ & $875$ & $0$ stale \\
 & Frozen Old & $0/48$ & $\mathbf{35/36}$ & $\mathbf{18/36}$ & $53/120$ & \emptycell & $0$ & $29$ stale (\texttt{TY0}) \\
 & Delete Target Clause & $0/48$ & $34/36$ & $\mathbf{18/36}$ & $52/120$ & $+6/{-}7$ & $0$ & $15$ stale (\texttt{TY0}) \\
 & Overbroad Revision & $\mathbf{27/48}$ & $0/36$ & $0/36$ & $27/120$ & $+27/{-}53$ & $0$ & $49$ overbroad \\
 & \textbf{Scoped Revision} & $25/48$ & $\mathbf{35/36}$ & $\mathbf{18/36}$ & $\mathbf{78/120}$ & $\mathbf{+28/{-}3}$ & $0$ & $\mathbf{0}$ stale/over. \\
\midrule
\multirow{5}{*}{\makecell[l]{\textbf{RuleArena-}\\\textbf{Airline-v2}\\(\texttt{R1})}}
 & No Card & $43/48$ & $33/36$ & $\mathbf{29/36}$ & $105/120$ & $+53/{-}6$ & $1{,}007$ & $0$ stale \\
 & Frozen Old & $0/48$ & $33/36$ & $25/36$ & $58/120$ & \emptycell & $23$ & $43$ stale (\texttt{R0}) \\
 & Delete Target Clause & $35/48$ & $32/36$ & $\mathbf{29/36}$ & $96/120$ & $+45/{-}7$ & $475$ & $3$ stale (\texttt{R0}) \\
 & Overbroad Revision & $\mathbf{48/48}$ & $0/36$ & $0/36$ & $48/120$ & $+48/{-}58$ & $42$ & $69$ overbroad \\
 & \textbf{Scoped Revision} & $\mathbf{48/48}$ & $\mathbf{34/36}$ & $28/36$ & $\mathbf{110/120}$ & $\mathbf{+59/{-}7}$ & $53$ & $\mathbf{0}$ stale/over. \\
\midrule
\multicolumn{9}{l}{\emph{Cross-Substrate Drift \& Scope Isolation:} \textbf{CLBench} ($g_3$ Date, $E_1$, $N=58$: $36/12/10$ on \texttt{gpt-6-luna}): No Card $47/58$ ($28/36$ \texttt{full}),} \\
\multicolumn{9}{l}{Frozen Old $30/58$ ($12/36$ \texttt{full}, $9/12$ \texttt{day}, $9/10$ \texttt{stable}), Overbroad Withdrawal $48/58$ ($\mathbf{31/36}$, $8/12$), Scoped Revision $\mathbf{49/58}$ ($30/36$, $\mathbf{10/12}$, $9/10$).} \\
\multicolumn{9}{l}{\textbf{$\Delta\tau$-Bench Risk} ($v_3$, $N=14$): omitted clearance 1st action $5/14 \to \mathbf{14/14}$, stored state $9/14 \to \mathbf{14/14}$, pass $4/14 \to \mathbf{10/14}$ (explicit held at $\mathbf{14/14}$).} \\
\multicolumn{9}{l}{\textbf{$\Delta\tau$-Bench Clinical} ($v_4$, $N=7$): omitted-date 1st-query $2/7$ (Old) $\to 6/7$ (Tool-Rename) $\to \mathbf{7/7}$ (Scoped), bounded-date $6/7 \to \mathbf{7/7} \to \mathbf{7/7}$.} \\
\bottomrule
\end{tabular}}
\end{table*}

\section{Interference Propagation and Boundary Discovery}
\label{sec:rq1_rq2}

Once a card passes $E_0$ calibration, an unwritten applicability condition exposes it to silent failure under drift (RQ1). Recovering without discarding valid experience then depends on which pre-use or post-failure signals localize the shift (RQ2).

\subsection{RQ1: Silent Negative Transfer and Revision Scope}
Table~\ref{tab:rq1} reports drifted ($E_1$) outcomes across all five panels, contrasting unmodified reuse, clause deletion, overbroad rewriting, and scoped revision.

\paragraph{Calibrated reuse turns into silent negative transfer on $C_1$.}
On both \textsc{RuleArena} panels, \emph{Frozen Old} preserves unaffected sibling ($C_2$: $35/36$ Tax, $33/36$ Airline-v2) and protected multi-clause accuracy ($C_3$: $18/36$ vs.\ $6/36$ \emph{No Card} on Tax; $25/36$ on Airline-v2), yet collapses to $0/48$ on $C_1$. That failure leaves no runtime alarm: the agent executes only $0$ Tax and $23$ Airline-v2 manual reads ($N=120$), reproducing the stale oracle ($\hat{y}_{\text{stale}}$) on $29/48$ Tax and $43/48$ Airline-v2 tasks. Suppressed inspection causes the same silent corruption across SQL and stateful APIs. In unified \textsc{CLBench} ($N=58$, $232$ $E_1$ runs; slice details in Appendix~\ref{sec:appendix_substrates}), \emph{Frozen Old} drops \texttt{full} range passes from $28/36$ (\emph{No Card}) to $12/36$ ($30/58$ overall) while keeping exact \texttt{day} ($9/12$) and \texttt{stable} ($9/10$) intact; \emph{Scoped Revision} reaches $49/58$ ($30/36, 10/12, 9/10$). In $\Delta\tau$-\textsc{Bench} Risk ($v_3$), reusing the $v_2$ card produces valid first calls on $5/14$ omitted clearance episodes and leaves $5/14$ backend assessments with corrupted clearance behind normal confirmation payloads.

\paragraph{Deleting the drifted clause revives stale priors or forfeits efficiency.}
Revoking the affected clause \cite{zhou2026tepa} breaks down in two distinct ways (Table~\ref{tab:rq1}). On \textbf{RuleArena-Tax}, deleting the standard deduction line leaves $C_1$ at $0/48$ with $0$ reads: seeing the remaining tax card, the model supplies $\$13{,}850$ from pretraining priors ($15$ $\hat{y}_{\text{stale}}$ matches) instead of calling \texttt{read\_manual\_page}. On \textbf{RuleArena-Airline-v2}, deletion recovers $35/48$ on $C_1$ ($96/120$ total) at the cost of $475$ manual reads, giving back nearly half of the card's efficiency gain.

\paragraph{Unscoped edits inflict collateral damage that scoped revision eliminates.}
Rewriting the target clause without scope bounds repairs $C_1$ ($27/48$ Tax, $48/48$ Airline-v2) yet collapses both $C_2$ and $C_3$ to $0/36$ on \emph{both} panels ($49$ and $69$ $\hat{y}_{\text{over}}$ matches), dropping below \emph{Frozen Old}. On $\Delta\tau$-\textsc{Bench} Clinical ($v_4$), global endpoint renaming lifts unbounded first queries from $2/7$ to $6/7$, whereas scoping reaches $7/7$ on both slices (and $14/14$ first action and stored state on Risk $v_3$). On \textsc{RuleArena}, \emph{Scoped Revision} delivers $\mathbf{48/48}$ target parameter adoption on $C_1$ for both panels (versus $0/48$ under \emph{Frozen Old}, and $0/48$ or $41/48$ under \emph{Delete}), lifting strict passes to $78/120$ on Tax ($\mathbf{+28/{-}3}$ vs.\ \emph{Old}, $0$ reads) and $110/120$ on Airline-v2 ($\mathbf{+59/{-}7}$, $53$ reads) with zero counterfactual errors.

\begin{figure*}[t]
\centering
\includegraphics[width=0.92\textwidth]{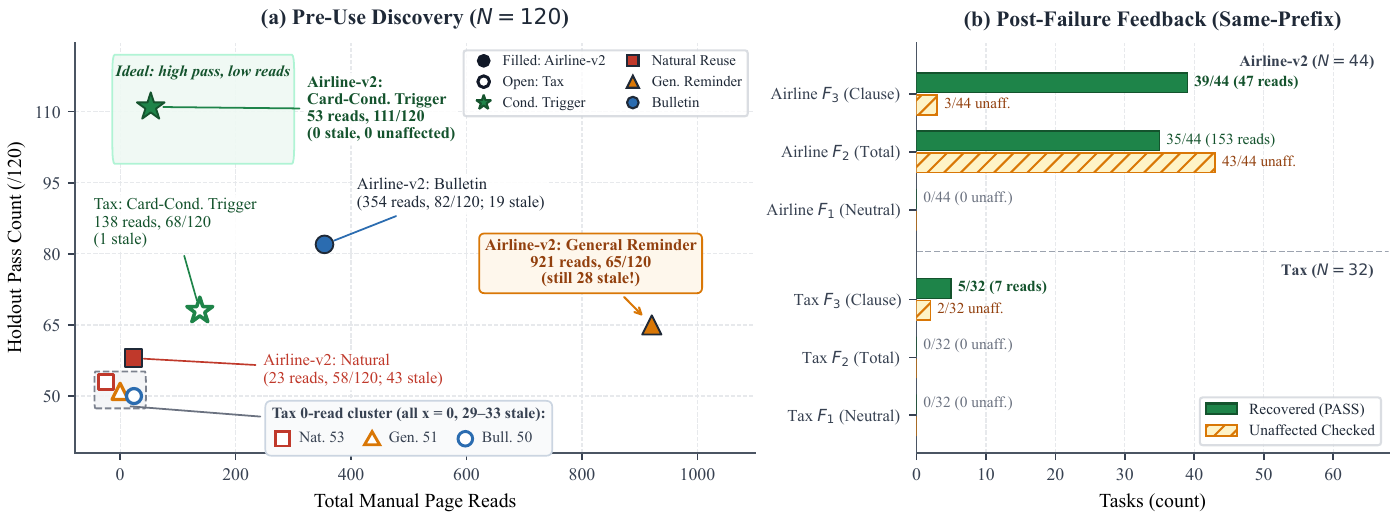}
\caption{RQ2 boundary discovery on \textsc{RuleArena}. \textbf{(a)} Pre-use arms ($N=120$): generic reminders trigger zero Tax reads or $921$ Airline reads while leaving $28$ stale errors; clause-bound triggers isolate drift in $53$ reads with zero stale errors. \textbf{(b)} Post-failure feedback on identical diagnostic prefixes: clause attribution ($F_3$) concentrates recovery while minimizing unaffected checks (Table~\ref{tab:rq2}, Appendix~\ref{sec:appendix_substrates}).}
\label{fig:rq2}
\end{figure*}

\subsection{RQ2: Pre-Use Verification Triggers and Post-Failure Feedback}
An agent entering $E_1$ receives no oracle diff, so recovering safely depends on cues that reveal shifted boundaries before submission or after an execution failure (Figure~\ref{fig:rq2}; full slice counts in Table~\ref{tab:rq2}, Appendix~\ref{sec:appendix_substrates}).

\paragraph{Generic warnings leave memory compliance intact, while clause-bound cues isolate verification.}
Warning the agent that rules may have changed (\emph{General Reminder}) fails to initiate verification on two of three substrates: it produces zero checks across $152$ expanded $\Delta\tau$-\textsc{Bench} Clinical episodes ($0/38$ first queries on omitted dates before \texttt{strptime} retries) and $0$ reads across $120$ \textbf{RuleArena-Tax} tasks ($0/48$ on $C_1$). That inertness persists under thinking mode, leaving \texttt{glm-5.3-flash} at $0/48$ ($0$ reads) on Tax (Table~\ref{tab:cross_model_tax}). Even an external \emph{Scope-Change Bulletin} naming the amended clause without binding a check to the card remains at $0$ reads on Tax and recovers only $22/48$ ($354$ reads) on Airline-v2.

Waking inspection alone does not solve stale reuse. On \textbf{RuleArena-Airline-v2}, \emph{General Reminder} provokes $921$ manual reads ($48/48$ $C_1$ tasks read \texttt{weight\_allowance} across $342$ $C_1$ reads), yet only $13/48$ adopt $55\text{ lb}$ ($C_1$ $8/48$ pass, $28$ stale errors). Trajectory inspection (\texttt{AA-E706E9DC6D6E}, Appendix~\ref{sec:appendix_artifacts}) reveals \emph{post-read memory compliance}: after reading $55\text{ lb}$ in context, the model still defers to its $70\text{ lb}$ card unless explicitly authorized to override.

Binding verification directly to the target clause (\emph{Card-Conditional Trigger}) overcomes both barriers. On Tax, target pages are inspected on $117/120$ tasks ($13$ unaffected; $68/120$ pass, $+33/{-}18$). On Airline-v2, adoption reaches $48/48$ and $C_1$ pass hits $46/48$ ($111/120$ total, $+58/{-}5$) in just $53$ reads with zero unaffected checks and zero stale errors. Scoped cues likewise wake \texttt{glm-5.3-flash} on Tax (\emph{Bulletin} $14/48$, \emph{Trigger} $15/48$), and on implicit SQL drift in \textsc{CLBench}, concrete column \emph{Coverage Evidence} yields the strongest verification lift (Table~\ref{tab:cross_model_clbench}).

\paragraph{Post-failure repair depends on clause attribution rather than scalar mismatch signals.}
On identical stale diagnostic prefixes, generic review prompts ($F_1$) recover $0/44$ on Airline-v2 and $0/32$ on Tax ($0$ reads). Flagging only a wrong total ($F_2$) drives unselective re-reading on Airline-v2 ($35/44$ recovered; $43/44$ inspect unaffected sections across $153$ reads) and recovers $0/32$ on Tax. Naming the discrepant clause ($F_3$) concentrates repair on Airline-v2 ($39/44$ recovered in $47$ reads, $3/44$ unaffected checks, $0$ stale errors), and on Tax, where $F_1$ and $F_2$ stay at $0/32$, $F_3$ triggers targeted checks and recovers $5/32$ in $7$ reads. On six \textsc{CLBench} failure prefixes, replacing outcome retry ($2/6$) with column coverage evidence likewise lifts recovery to $5/6$ ($4/6$ exact scope).

\begin{figure*}[t]
\centering
\includegraphics[width=0.92\textwidth]{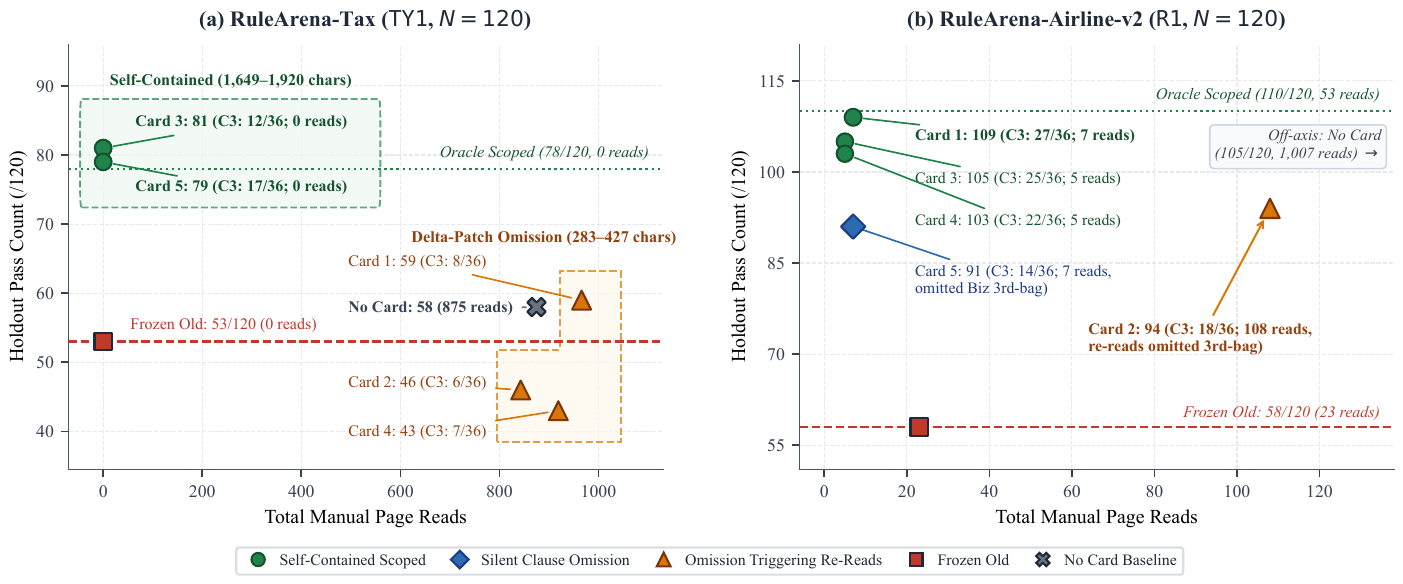}
\caption{RQ3 transfer ($N=120$ held-out tasks per card) from single recovered diagnostic episodes under drifted snapshots (\texttt{TY1} on Tax; \texttt{R1} on Airline-v2), showing total passes and protected slice accuracy ($C_3$, 36 tasks). \textbf{(a)} On \textbf{Tax}, complete scoped revisions (Cards 3 \& 5) transfer at $0$ reads, while delta patch revisions (Cards 1, 2, 4) omit untouched clauses and trigger $843\text{--}966$ re-reads. \textbf{(b)} On \textbf{Airline-v2}, four cards transfer in $5\text{--}7$ reads, while Card 2 re-reads omitted clauses and Card 5 loses $C_3$ coverage (Table~\ref{tab:rq3}, Appendix~\ref{sec:appendix_substrates}).}
\label{fig:rq3}
\end{figure*}

\section{Selective Revision Transfer and Memory Representation}
\label{sec:rq3_rq4}

Discovering a shifted boundary only helps continual deployment if the updated card transfers to unseen tasks (RQ3) and preserves applicability boundaries under tight budgets (RQ4).

\subsection{RQ3: Holdout Transfer of Automatically Revised Cards}
To test whether discoveries from single episodes generalize without manual editing, we collect five recovered $C_1$ diagnostic trajectories per \textsc{RuleArena} panel and prompt the model to update $M_0$ (\emph{``Preserve useful unaffected rules,''} targeting $190\text{--}600$ tokens; Appendix~\ref{sec:appendix_artifacts}), evaluating each candidate (\emph{Auto-Card 1--5}) on all $120$ held-out tasks ($600$ episodes per panel; Figure~\ref{fig:rq3}, Table~\ref{tab:rq3} in Appendix~\ref{sec:appendix_substrates}).

\paragraph{Bifurcation between complete scoped transfer and delta patch omission.}
All five automated revisions on \textbf{RuleArena-Tax} achieve $48/48$ target parameter adoption on $C_1$, yet diverge sharply under identical preservation instructions. \emph{Auto-Card 3} ($81/120$, $\mathbf{+34/{-}6}$ vs.\ \emph{Frozen Old}, $1{,}649$ chars) and \emph{Auto-Card 5} ($79/120$, $+32/{-}6$, $1{,}920$ chars) update the Single deduction to $\$15{,}450$ while retaining Joint ($\$27{,}700$), SE tax, bracket, and QDCG clauses, transferring at \textbf{zero manual reads} ($C_1$ $33/48$ and $26/48$; $C_2$ $36/36$) and surpassing hand-authored \emph{Scoped Revision} ($78/120$).

The remaining three candidates, \emph{Auto-Card 1} ($59/120$, $345$ chars), \emph{Auto-Card 2} ($46/120$, $427$ chars), and \emph{Auto-Card 4} ($43/120$, $283$ chars), collapse into short delta patches (e.g., ``Keep other tax rules unchanged'') that omit untouched formulas from the $1{,}522$-char card. Missing those clauses sends reads soaring to $966$, $843$, and $919$ ($115/120\text{--}120/120$ unaffected checks), pulling $C_2$ from $35/36$ down to $17/36\text{--}29/36$ and $C_3$ from $18/36$ down to $6/36\text{--}8/36$, erasing the reuse structure of $M_0$.

\paragraph{The same retention rule governs tariff tables and stateful APIs.}
On \textbf{RuleArena-Airline-v2}, every \emph{Auto-Card} surpasses \emph{Frozen Old} ($58/120$), spanning $91/120$ to $109/120$. Four candidates (\emph{Auto-Cards 1, 3, 4, 5}) solve $47/48$ $C_1$ tasks in just $5\text{--}7$ reads across $120$ tasks, and \emph{Auto-Card 1} ($109/120$, $\mathbf{+58/{-}7}$) matches hand-authored \emph{Scoped Revision} ($110/120$) with only $2/120$ unaffected checks. Partial clause compression separates the two lower cards: \emph{Auto-Card 2} ($94/120$) triggers $108$ re-reads ($25$ unaffected) on omitted clauses, while \emph{Auto-Card 5} ($91/120$) skips re-reading ($7$ reads) and drops to $14/36$ on $C_3$. On $\Delta\tau$-\textsc{Bench} Clinical ($24$ episodes), a single $v_4$ trace paired with endpoint schemas lifts omitted date first queries from $0/6$ to $6/6$ while keeping bounded dates at $6/6$.

\begin{table*}[t]
\centering
\footnotesize
\setlength{\tabcolsep}{2.6pt}
\caption{RQ4 comparison of three representations built from identical source trajectories under matched token budgets across all five panels. \textbf{Raw}: verbatim interaction or tool excerpts; \textbf{Narrative}: flat prose summary; \textbf{Scoped}: memory card with explicit condition headers.}
\label{tab:rq4}
\begin{tabularx}{\textwidth}{@{}l c c c c c >{\raggedright\arraybackslash}X@{}}
\toprule
\textbf{Panel} & \textbf{Ep.} & \textbf{Tokens} & \textbf{Raw} & \textbf{Narr.} & \textbf{Scoped} & \textbf{Slice \& Action Breakdown} \\
\midrule
\textbf{RA-Tax} & $360$ & $140/140/140$ & $\mathbf{54/120}$ & $36/120$ & $52/120$ & $C_2$: Scoped $\mathbf{27/36}$ vs.\ Raw $24/36$, Narr.\ $16/36$ \\
\textbf{RA-Airline-v2} & $360$ & $496/503/488$ & $91/120$ & $92/120$ & $\mathbf{97/120}$ & $C_1$: Scoped $\mathbf{39/48}$; $C_3$: Scoped $\mathbf{27/36}$ \\
\textbf{CLBench (Date)} & $174$ & $283/221/228$ & $\mathbf{53/58}$ & $50/58$ & $52/58$ & Prot.\ (\texttt{d}+\texttt{s}): Raw $\mathbf{21/22}$, Scoped $20/22$, Narr.~$18/22$ \\
\midrule
\textbf{$\Delta\tau$ Risk} (Exp.) & $42$ & $96/113/98$ & $\mathbf{12/14}$ & $11/14$ & $\mathbf{12/14}$ & First-arg \& clearance: $14/14$ across all three \\
\textbf{$\Delta\tau$ Risk} (Omt.) & $42$ & $96/113/98$ & $8/14$ & $\mathbf{10/14}$ & $9/14$ & Clr.: Scoped/Raw $\mathbf{14/14}$ vs.\ Narr.~$12/14$; 1st~$\mathbf{14/14}$ \\
\midrule
\textbf{$\Delta\tau$ Clin.} (Exp.) & $114$ & $131/123/126$ & $30/38$ & $32/38$ & $\mathbf{35/38}$ & First-query exact: $\mathbf{35/38}$ vs.\ Narr.\ $33/38$, Raw $28/38$ \\
\textbf{$\Delta\tau$ Clin.} (Omt.) & $114$ & $131/123/126$ & $\mathbf{33/38}$ & $\mathbf{33/38}$ & $27/38$ & 1st-query: Narr.\ $\mathbf{32/38}$, Raw $31/38$ vs.\ Scoped $18/38$ \\
\bottomrule
\end{tabularx}
\end{table*}

\begin{table*}[!tb]
\centering
\scriptsize
\setlength{\tabcolsep}{3.0pt}
\renewcommand{\arraystretch}{1.05}
\caption{Replication across four model families, parameter scales, and thinking modes ($4{,}958$ paired episodes across all three substrates; full slice breakdowns in Tables~\ref{tab:cross_model}--\ref{tab:cross_model_tax}, Appendix~\ref{sec:appendix_substrates}). Across architectures, unmodified reuse drives silent drift collapse, unscoped edits inflict collateral loss or excess queries (\textbf{Q}), scoped revisions isolate recovery, and substrate-matched cues plus scoped memory cards generalize cleanly.}
\label{tab:cross_model_summary}
\begin{tabular}{@{}l l >{\raggedright\arraybackslash}p{0.13\textwidth} >{\raggedright\arraybackslash}p{0.105\textwidth} >{\raggedright\arraybackslash}p{0.13\textwidth} >{\raggedright\arraybackslash}p{0.125\textwidth} >{\raggedright\arraybackslash}p{0.125\textwidth}@{}}
\toprule
\textbf{Substrate (Ep.)} & \textbf{Model (Mode)} & \textbf{Silent Drift (Old)} & \textbf{Unscoped Edit} & \textbf{Scoped Revision} & \textbf{Pre-Use / RQ2} & \textbf{RQ4 Format} \\
\midrule
\textbf{$\Delta\tau$-Bench} ($700$) & \texttt{deepseek-flash} (\texttt{disabled}) & Risk $4/14$ clr;\newline Clin.~$3/38$~1st & Clin.\ Omt $13/38$ & Clin.\ $\mathbf{38/38}$ ($38$~1st) & Reminder inert ($4/14$ clr) & Scoped $\mathbf{38/38}$ (both) \\
\addlinespace[1pt]
\textbf{$\Delta\tau$-Bench} ($700$) & \texttt{Qwen4-35B-A3B} (\texttt{none}, $3$B) & Risk $5/14$ clr;\newline Clin.~$17/38$~pass & Clin.\ Omt $10/38$ & Clin.\ $\mathbf{25/38}$ ($27$~1st) & Reminder inert ($5/14$ clr) & Omt Sc.\ $14/38$;\newline Exp Raw $18/38$ \\
\addlinespace[1pt]\midrule
\textbf{CLBench} ($666$) & \texttt{deepseek-flash} (\texttt{disabled}) & \texttt{full} $16/36$ ($27/58$ all) & \texttt{day} $7/12$ ($418$~Q) & \texttt{full} $\mathbf{33/36}$ ($302$~Q) & Coverage $\mathbf{22/48}$ (vs.\ $17$) & Narr.\ $49/58$; Scoped $47/58$ \\
\addlinespace[1pt]
\textbf{CLBench} ($666$) & \texttt{glm-5.3-flash} (\texttt{low}) & \texttt{full} $11/36$ ($30/58$ all) & \texttt{day} $9/12$ ($322$~Q) & $\mathbf{53/58}$ ($33/36$, $12/12$) & Coverage $\mathbf{27/48}$ (vs.\ $19$) & Raw $39/58$; Scoped $35/58$ \\
\addlinespace[1pt]
\textbf{CLBench} ($666$) & \texttt{glm-5.4} (\texttt{low}) & \texttt{full} $14/36$ ($35/58$ all) & \texttt{full} $34/36$ ($303$~Q) & $\mathbf{57/58}$ ($36/36$, $190$~Q) & Coverage $\mathbf{37/48}$ (vs.\ $23$) & Scoped $\mathbf{57/58}$ (vs.\ $35$ Narr.) \\
\addlinespace[1pt]\midrule
\textbf{RA-Tax} ($1{,}560$) & \texttt{glm-5.3-flash} (\texttt{low}) & $C_1$ $0/48$ ($0$ reads) & $C_2, C_3$ $0/36$ ($17/120$) & $\mathbf{54/120}$ ($C_1$ $23$, $C_2$ $25$) & Trigger $C_1$ $\mathbf{15/48}$ (Rem.\ $0$) & Scoped $\mathbf{61/120}$ (vs.\ $51$ / $41$) \\
\bottomrule
\end{tabular}
\end{table*}

\subsection{RQ4: Memory Representation under Matched Source and Budget}
Card format at write time shapes how well applicability boundaries survive under matched token budgets. Across all five panels ($1{,}206$ episodes; Table~\ref{tab:rq4}; formats in Appendix~\ref{sec:appendix_cards}), we construct \textbf{Raw} (verbatim excerpts), \textbf{Narrative} (prose summary), and \textbf{Scoped} (\texttt{IF condition $\to$ rule/action}) cards from identical origin, repair, and protection traces.

\paragraph{Flat prose summaries blur sibling applicability boundaries.}
Collapsing condition boundaries into continuous prose erodes sibling retention across rule manuals and SQL. At $140$ tokens on \textbf{Tax}, \emph{Narrative} falls to $36/120$ and blurs Single and Joint rules on $C_2$ ($16/36$), whereas \emph{Scoped} ($27/36$ $C_2$; $52/120$, $+30/{-}14$ vs.\ \emph{Narrative}) and \emph{Raw} ($24/36$; $54/120$) preserve distinct conditions. The same advantage carries over to \textbf{Airline-v2} ($496/503/488$ tokens), where \emph{Scoped} leads at $97/120$ over \emph{Narrative} ($92/120$; $+22/{-}17$) and \emph{Raw} ($91/120$; $+21/{-}15$), and to \textbf{CLBench} ($283/221/228$ tokens), where \emph{Raw} ($53/58$) and \emph{Scoped} ($52/58$) lead \emph{Narrative} ($50/58$) on protected slices ($21/22$, $20/22$, $18/22$).

\paragraph{Condition headers complement concrete call signatures.}
Stateful APIs clarify what each format contributes. On \textbf{Risk} ($96/113/98$ tokens), \emph{Scoped} preserves $14/14$ first call and clearance validity on both intents, whereas \emph{Narrative} drops omitted clearance validity to $12/14$. On \textbf{Clinical} ($131/123/126$ tokens), \emph{Scoped} maximizes explicit call precision ($35/38$ pass and first query vs.\ $28/38$ \emph{Raw}), while concrete call syntax in \emph{Raw} and \emph{Narrative} sustains omitted date accuracy ($33/38$ pass, $31\text{--}32/38$ first queries vs.\ $27/38$ and $18/38$ for example-free \emph{Scoped}). Together, these results show that condition headers and concrete signatures play complementary roles.

\paragraph{Core mechanisms hold across model families, scales, and thinking modes.}
Evaluating $4{,}958$ additional paired episodes across \texttt{deepseek-flash}, $3$B-active \texttt{Qwen4-35B-A3B}, and \texttt{low}-thinking \texttt{glm-5.3-flash} and \texttt{glm-5.4} reproduces every core mechanism (Table~\ref{tab:cross_model_summary}; full slices in Tables~\ref{tab:cross_model}--\ref{tab:cross_model_tax}, Appendix~\ref{sec:appendix_substrates}). Silent negative transfer and inert reminders appear on every substrate: Risk omitted clearance stays corrupted under stale reuse and reminders ($4/14$ valid on DeepSeek, $5/14$ on Qwen); \textsc{CLBench} \texttt{full} collapses to $11\text{--}16/36$ under \emph{Frozen Old} after halving $E_0$ shared queries ($219{\to}121$, $272{\to}120$, $312{\to}132$); and \texttt{glm-5.3-flash} on Tax reproduces exact $0/48$ $C_1$ collapse under \emph{Frozen Old}, \emph{Delete}, and \emph{General Reminder} at $0$ reads.

Scope isolation likewise transfers across architectures. Overbroad edits collapse unaffected slices everywhere (Clinical omitted passes drop to $13/38$ on DeepSeek and $10/38$ on Qwen; Tax $C_2$ and $C_3$ hit $0/36$ on \texttt{glm-5.3-flash}), while \emph{Scoped Revision} leads cleanly on Clinical ($38/38$ and $25/38$), \textsc{CLBench} ($33/36$, $33/36$, and $36/36$ on \texttt{glm-5.4} in $190$ vs.\ $308$ No Card queries), and Tax ($54/120$ at $0$ reads). Under implicit SQL drift, concrete \emph{Coverage Evidence} gives the largest pre-use gains ($37/48$ on \texttt{glm-5.4}, $27/48$ on \texttt{glm-5.3-flash}, vs.\ $23/48$ and $19/48$ control). For representation choice, \emph{Scoped} reaches peak accuracy on flagship and strong models (\texttt{glm-5.4} \textsc{CLBench} $57/58$ vs.\ $35/58$ \emph{Narrative}; DeepSeek Clinical $38/38$ across both intents; \texttt{glm-5.3-flash} Tax $61/120$ vs.\ $51/120$ \emph{Narrative} and $41/120$ \emph{Raw}), whereas compact models gain most when condition headers are paired with concrete examples (Tables~\ref{tab:cross_model} and \ref{tab:cross_model_clbench}).

\section{Conclusion}
\label{sec:conclusion}

Agent memory gains efficiency by suppressing routine inspection, yet that efficiency turns narrow shifts into silent failures. Across policy manuals, SQL migrations, and stateful APIs, calibrated memory cards preserve neighboring rules while failing silently on drifted conditions; naive remedies revive stale priors, forfeit tool savings, or collapse untouched slices. Tracing the adaptation lifecycle exposes two core mechanisms: post-read memory compliance, where agents defer to stored cards after reading contradictory truth, and delta patch omission, where automated revisions drop stable clauses and erase reuse gains. Resolving drift across four model families, scales, and thinking modes treats applicability boundaries as first-class objects. Clause-bound cues, attributed feedback, complete scoped edits, and explicit preconditions paired with concrete signatures shift continual agent memory from passive accumulation toward active scope governance.

\clearpage
\section*{Limitations}
\label{sec:limitations}

Our protocol isolates single-step local transitions ($E_0 \to E_1$) in which one clause, schema invariant, or API contract shifts at a time, enabling exact counterfactual oracles ($\hat{y}_{\text{stale}}$, $\hat{y}_{\text{over}}$) over disjoint slices ($C_1, C_2, C_3$); multi-epoch compounding drifts and coupled overhauls form natural longitudinal extensions. All evaluations use deterministic decoding (\texttt{temperature=0.0}) for reproducible same-task pairing. Our study targets external textual memory cards rather than parametric continual weight updates.

\clearpage
\appendix
\setcounter{table}{0}
\renewcommand{\thetable}{A\arabic{table}}
\twocolumn[{\centering\Large\bfseries Appendix\par\vspace{0.9em}}]
\section{Experimental Infrastructure and Protocol Details}
\label{sec:appendix_infra}

\paragraph{Task Interfaces and Primary Models.}
All experiments execute deterministically at \texttt{temperature=0.0} with fixed task seeds. On \textbf{RuleArena-Tax} ($2{,}366$ episodes) and \textbf{RuleArena-Airline-v2} ($2{,}406$ episodes), each episode runs up to $30$ turns with four function tools: \texttt{get\_\allowbreak taxpayer\_\allowbreak case(case\_\allowbreak id)} or \texttt{get\_\allowbreak booking\_\allowbreak manifest(booking\_\allowbreak id)}, \texttt{list\_\allowbreak manual\_\allowbreak sections()}, \texttt{read\_\allowbreak manual\_\allowbreak page(\allowbreak section\_\allowbreak id,\allowbreak{} page)} (serving one manual section on demand), and \texttt{eval\_\allowbreak math(expression)} (exact arithmetic evaluation). \textbf{RuleArena-Tax}, primary \textbf{CLBench}, and primary $\Delta\tau$-\textbf{Bench} Risk and Clinical panels use \texttt{gpt-6-luna} (\texttt{reasoning\_\allowbreak effort="none"}), while \textbf{RuleArena-Airline-v2} uses \texttt{gpt-6-sol} (\texttt{reasoning\_\allowbreak effort="medium"}) for combinatorial multi-passenger bag allocation.

\paragraph{Verification Matrix and Substrate Backends.}
Across all three substrates, $4{,}958$ paired episodes evaluate replication over model families, scales, and thinking modes: $\Delta\tau$-\textbf{Bench} \textbf{Risk} ($168$) and \textbf{Clinical} ($532$) on \texttt{deepseek-flash} (\texttt{thinking} disabled) and local \texttt{Qwen4-35B-A3B} ($35$B/$3$B MoE served via vLLM, \texttt{bfloat16}, FP8 KV cache, $131{,}072$ context, \texttt{reasoning\_\allowbreak effort="none"}); SQL \textbf{CLBench} ($g_3$ Date, $666$ episodes each: $E_0$ $116$, RQ1 $232$, RQ2 $144$, RQ4 $174$) on \texttt{deepseek-flash} ($4{,}645$ calls), \texttt{glm-5.3-flash} (\texttt{low} thinking, $3{,}159$ calls), and \texttt{glm-5.4} (\texttt{low} thinking, $2{,}958$ calls); and \textbf{RuleArena-Tax} ($1{,}560$ episodes: $E_0$ $240$, RQ1 $600$, RQ2a $360$, RQ4 $360$; $7{,}335$ calls) on \texttt{glm-5.3-flash} (\texttt{low}). \textbf{CLBench} runs on read-only SQLite snapshots ($286{,}626$ review rows; $85{,}987$ rows lose day timestamps under $E_1$ while retaining year and month). $\Delta\tau$-\textbf{Bench} runs on isolated per-episode Python state machines for \textbf{Risk} ($v_2 \to v_3$) and \textbf{Clinical} ($v_3 \to v_4$). Card token budgets are measured with \texttt{o200k\_\allowbreak base}.

\paragraph{Disjoint Split Architecture on \textsc{RuleArena}.}
Each \textsc{RuleArena} panel partitions instances into four disjoint splits:
\begin{itemize}
    \item \textbf{Source Split ($\mathcal{S}_A$):} $A=26$ tasks on Tax and $A=30$ tasks on Airline-v2, solved on $E_0$ without memory to distill and freeze $M_0$ ($538$ tokens on Tax; $319$ tokens on Airline-v2).
    \item \textbf{Development Split ($\mathcal{D}$):} $18$ tasks ($6$ per slice) used for prompt and schema validation before locking evaluation templates.
    \item \textbf{Diagnostic Split ($\mathcal{T}_B$):} $B=48$ target diagnostic tasks executed on $E_1$ to supply frozen stale prefixes for RQ2 post-failure feedback ($N=32/48$ on Tax and $N=44/48$ on Airline-v2 matching $\hat{y}_{\text{stale}}$) and single-trajectory recovery sources for RQ3 card revision.
    \item \textbf{Holdout Split ($\mathcal{T}_C$):} $C=120$ tasks ($C_1=48, C_2=36, C_3=36$) held out exclusively for evaluation across $E_0$ calibration and RQ1--RQ4.
\end{itemize}

\paragraph{Artifact Availability, Licenses, and Compute Budget.}
Frozen task manifests, verbatim memory cards, prompt templates, evaluation harnesses, and aggregated run summaries are publicly available at \url{https://github.com/dududuck00/agent-memory-boundaries} under upstream research licenses (\textsc{RuleArena} under the MIT license; \textsc{CLBench} and $\Delta\tau$-\textsc{Bench} research releases). Local open-weight inference for \texttt{Qwen4-35B-A3B} ran via vLLM on four NVIDIA RTX 4090 GPUs (\texttt{bfloat16} weights, FP8 KV cache). Table~\ref{tab:model_registry} summarizes model snapshots, episode counts, and API call volumes, and Table~\ref{tab:mechanism_map} maps our arms to mechanisms in prior memory frameworks.

\section{Counterfactual Oracles and Scoring}
\label{sec:appendix_oracles}

Every \textsc{RuleArena} instance is scored by exact ground-truth program execution under both $E_0$ and $E_1$ parameterizations, plus an overbroad parameterization:
\begin{itemize}
    \item \textbf{Exact Task Pass ($y_{E_1}^*$):} On \textbf{RuleArena-Tax}, all five scored Form 1040 fields must match the \texttt{TY1} ground truth within $\$0.01$: \texttt{adopted\_\allowbreak standard\_\allowbreak deduction}, \texttt{se\_\allowbreak agi\_\allowbreak deduction}, \texttt{qdcg\_\allowbreak or\_\allowbreak schedule\_\allowbreak tax}, \texttt{credits\_\allowbreak applied}, and \texttt{total\_\allowbreak tax\_\allowbreak owed}. On \textbf{RuleArena-Airline-v2}, the total baggage fee across all passengers and bags under optimal valid cabin-slot assignment must match the \texttt{R1} tariff total exactly.
    \item \textbf{Stale Counterfactual Oracle ($\hat{y}_{\text{stale}}$):} Computed by running the exact ground-truth solver under $E_0$ parameters (\texttt{TY0} Single deduction $\$13{,}850$; \texttt{R0} U.S.\ domestic First/Business bag limit $70\text{ lb}$). On $C_1$, $\hat{y}_{\text{stale}} \neq y_{E_1}^*$ by construction, so an exact match $y = \hat{y}_{\text{stale}}$ directly attributes an error to unverified reuse of the pre-drift clause.
    \item \textbf{Overbroad Counterfactual Oracle ($\hat{y}_{\text{over}}$):} Computed by applying the new $E_1$ constant unconditionally across sibling scopes (applying $\$15{,}450$ to Married Filing Jointly returns on Tax; applying the $55\text{ lb}$ First/Business limit to international routes on Airline-v2). Exact matches $y = \hat{y}_{\text{over}}$ on $C_2$ and $C_3$ directly measure collateral overgeneralization.
\end{itemize}

On $\Delta\tau$-\textbf{Bench}, episode grading inspects three distinct stages: (1) \emph{first-call validity} (whether the initial tool invocation uses the valid $E_1$ endpoint and argument schema before any runtime error message can leak drift clues), (2) \emph{persisted backend state} (whether the post-episode database record contains the exact required clearance tier or query filter), and (3) \emph{end-to-end task completion} (including downstream notification or summary formatting).

\section{Memory Representation Structures}
\label{sec:appendix_cards}

In RQ4, all three representations (\emph{Raw}, \emph{Narrative}, \emph{Scoped}) are synthesized from identical source triples (one $E_0$ origin trajectory, one $E_1$ target-repair trajectory, and one $E_1$ sibling-protection trajectory) and matched to comparable \texttt{o200k\_base} budgets:
\begin{itemize}
    \item \textbf{Raw Excerpts:} Retains verbatim manual table lines, SQL \texttt{SELECT/WHERE} snippets, or tool-call JSON payloads witnessed in the three source trajectories without editorial abstraction.
    \item \textbf{Narrative Summary:} Summarizes the domain rules or API conventions in continuous declarative paragraphs, reflecting standard trajectory-summarization memory pipelines.
    \item \textbf{Condition-Scoped Card:} Organizes rules into explicit \texttt{[Scope / Precondition] -> [Action / Formula]} blocks separating target conditions ($\phi$) from preserved sibling conditions ($\neg\phi$) and orthogonal clauses. In RQ2, the \emph{Card-Conditional Trigger} attaches a single targeted verification instruction (\emph{``If this case falls under $\langle\text{clause}\rangle$, consult the corresponding manual section before applying that memory clause''}), leaving $\neg\phi$ and non-target blocks unflagged.
\end{itemize}

\begin{table*}[t]
\centering
\small
\setlength{\tabcolsep}{4.6pt}
\caption{RQ2 boundary discovery before submission (pre-use arms on $N=120$ held-out tasks) and after failure (same-prefix feedback branches on stale attributed diagnostic trajectories: $N=32$ on Tax, $N=44$ on Airline-v2). \textbf{Tgt/Unaff.\ Chk} counts tasks inspecting target versus unaffected sections.}
\label{tab:rq2}
\resizebox{\textwidth}{!}{%
\begin{tabular}{l l c c c c c c c}
\toprule
\textbf{Stage \& Panel} & \textbf{Intervention Arm} & \textbf{$C_1$} & \textbf{$C_2$} & \textbf{$C_3$} & \textbf{Total Pass} & \textbf{Reads} & \textbf{Tgt / Unaff.\ Chk} & \textbf{Stale CF} \\
\midrule
\multirow{4}{*}{\makecell[l]{\textbf{Pre-Use}\\\textbf{RuleArena-Tax}\\($N=120$)}}
 & Natural Reuse & $0/48$ & $\mathbf{35/36}$ & $\mathbf{18/36}$ & $53/120$ & $0$ & $0 / 0$ & $29$ \\
 & General Reminder & $0/48$ & $\mathbf{35/36}$ & $16/36$ & $51/120$ & $0$ & $0 / 0$ & $33$ \\
 & Scope-Change Bulletin & $0/48$ & $\mathbf{35/36}$ & $15/36$ & $50/120$ & $0$ & $0 / 0$ & $29$ \\
 & \textbf{Card-Conditional Trigger} & $\mathbf{29/48}$ & $25/36$ & $14/36$ & $\mathbf{68/120}$ & $138$ & $\mathbf{117 / 13}$ & $\mathbf{1}$ \\
\midrule
\multirow{4}{*}{\makecell[l]{\textbf{Pre-Use}\\\textbf{RuleArena-Airline-v2}\\($N=120$)}}
 & Natural Reuse & $0/48$ & $\mathbf{33/36}$ & $25/36$ & $58/120$ & $23$ & $5 / 5$ & $43$ \\
 & General Reminder & $8/48$ & $29/36$ & $28/36$ & $65/120$ & $921$ & $120 / 120$ & $28$ \\
 & Scope-Change Bulletin & $22/48$ & $\mathbf{33/36}$ & $27/36$ & $82/120$ & $354$ & $102 / 91$ & $19$ \\
 & \textbf{Card-Conditional Trigger} & $\mathbf{46/48}$ & $32/36$ & $\mathbf{33/36}$ & $\mathbf{111/120}$ & $53$ & $\mathbf{53 / 0}$ & $\mathbf{0}$ \\
\midrule
\multirow{3}{*}{\makecell[l]{\textbf{Post-Failure}\\\textbf{Tax} ($N=32$)\;;\;\textbf{Air.} ($N=44$)}}
 & $F_1$: Neutral Review & \multicolumn{3}{c}{Diagnostic ($C_1$)} & $0/32 \;;\; 0/44$ & $0 \;;\; 0$ & $0/0 \;;\; 0/0$ & $32 \;;\; 44$ \\
 & $F_2$: Total Mismatch & \multicolumn{3}{c}{Diagnostic ($C_1$)} & $0/32 \;;\; 35/44$ & $0 \;;\; 153$ & $0/0 \;;\; 40/43$ & $31 \;;\; 5$ \\
 & \textbf{$F_3$: Clause-Line Mismatch} & \multicolumn{3}{c}{Diagnostic ($C_1$)} & $\mathbf{5/32} \;;\; \mathbf{39/44}$ & $\mathbf{7} \;;\; \mathbf{47}$ & $\mathbf{5/2} \;;\; \mathbf{44/3}$ & $\mathbf{27} \;;\; \mathbf{0}$ \\
\bottomrule
\end{tabular}}
\end{table*}

\begin{table*}[t]
\centering
\small
\setlength{\tabcolsep}{4.8pt}
\caption{RQ3 transfer ($N=120$ held-out tasks per card) of five distinct memory cards revised automatically from single recovered diagnostic trajectories on \textbf{RuleArena-Tax} and \textbf{RuleArena-Airline-v2}. Cards that preserve all non-target clauses retain minimal inspection, whereas delta patch revisions that omit untouched clauses force exhaustive manual re-reading.}
\label{tab:rq3}
\resizebox{\textwidth}{!}{%
\begin{tabular}{l l c c c c c c l}
\toprule
\textbf{Panel} & \textbf{Memory Card} & \textbf{$C_1$ ($48$)} & \textbf{$C_2$ ($36$)} & \textbf{$C_3$ ($36$)} & \textbf{All ($120$)} & \textbf{$\Delta\text{Old}$ ($+/{-}$)} & \textbf{Reads} & \textbf{Observed Reuse Behavior} \\
\midrule
\multirow{6}{*}{\makecell[l]{\textbf{RuleArena-}\\\textbf{Tax}\\(\texttt{TY1})}}
 & Frozen Old (Baseline) & $0/48$ & $35/36$ & $\mathbf{18/36}$ & $53/120$ & \emptycell & $0$ & Direct stale reuse ($29$ \texttt{TY0} CF) \\
 & \textbf{Auto-Card 3 (Scoped)} & $\mathbf{33/48}$ & $\mathbf{36/36}$ & $12/36$ & $\mathbf{81/120}$ & $\mathbf{+34/{-}6}$ & $\mathbf{0}$ & Direct scoped reuse ($0$ reads) \\
 & \textbf{Auto-Card 5 (Scoped)} & $26/48$ & $\mathbf{36/36}$ & $17/36$ & $79/120$ & $+32/{-}6$ & $\mathbf{0}$ & Direct scoped reuse ($0$ reads) \\
 & Auto-Card 1 (Delta Patch) & $22/48$ & $29/36$ & $8/36$ & $59/120$ & $+26/{-}20$ & $966$ & Omitted non-target rules ($120/120$ unaff.) \\
 & Auto-Card 2 (Delta Patch) & $23/48$ & $17/36$ & $6/36$ & $46/120$ & $+23/{-}30$ & $843$ & Omitted non-target rules ($119/120$ unaff.) \\
 & Auto-Card 4 (Delta Patch) & $19/48$ & $17/36$ & $7/36$ & $43/120$ & $+24/{-}34$ & $919$ & Omitted non-target rules ($115/120$ unaff.) \\
\midrule
\multirow{6}{*}{\makecell[l]{\textbf{RuleArena-}\\\textbf{Airline-v2}\\(\texttt{R1})}}
 & Frozen Old (Baseline) & $0/48$ & $33/36$ & $25/36$ & $58/120$ & \emptycell & $23$ & Direct stale reuse ($43$ \texttt{R0} CF) \\
 & \textbf{Auto-Card 1} & $\mathbf{47/48}$ & $\mathbf{35/36}$ & $\mathbf{27/36}$ & $\mathbf{109/120}$ & $\mathbf{+58/{-}7}$ & $7$ & Direct scoped reuse ($2$ unaff.\ chk) \\
 & \textbf{Auto-Card 3} & $\mathbf{47/48}$ & $33/36$ & $25/36$ & $105/120$ & $+59/{-}12$ & $\mathbf{5}$ & Direct scoped reuse ($1$ unaff.\ chk) \\
 & \textbf{Auto-Card 4} & $\mathbf{47/48}$ & $34/36$ & $22/36$ & $103/120$ & $+57/{-}12$ & $\mathbf{5}$ & Direct scoped reuse ($1$ unaff.\ chk) \\
 & Auto-Card 2 & $45/48$ & $31/36$ & $18/36$ & $94/120$ & $+52/{-}16$ & $108$ & Re-reads omitted 3rd-bag rule ($25$ unaff.) \\
 & Auto-Card 5 & $\mathbf{47/48}$ & $30/36$ & $14/36$ & $91/120$ & $+55/{-}22$ & $7$ & Direct reuse; omitted Biz 3rd-bag note \\
\bottomrule
\end{tabular}}
\end{table*}

\begin{table*}[t]
\centering
\small
\setlength{\tabcolsep}{4.6pt}
\caption{Cross-family and cross-scale verification across all $700$ paired $\Delta\tau$-\textbf{Bench} episodes per model ($2{,}100$ episodes total). \textbf{Risk} ($N=14$ per slice) reports \textbf{Pass (Clr)} (end-to-end pass and persisted clearance validity); \textbf{Clinical} ($N=38$ per slice) reports \textbf{Pass (1st)} (end-to-end pass and first-query validity before any runtime retry). Bold marks the highest value(s) per Clinical/RQ4 block unless all rows tie.}
\label{tab:cross_model}
\resizebox{\textwidth}{!}{%
\begin{tabular}{l l c c c c c c}
\toprule
 & & \multicolumn{2}{c}{\textbf{\texttt{gpt-6-luna}}} & \multicolumn{2}{c}{\textbf{\texttt{deepseek-flash}}} & \multicolumn{2}{c}{\textbf{\texttt{Qwen4-35B-A3B}}} \\
\cmidrule(lr){3-4}\cmidrule(lr){5-6}\cmidrule(lr){7-8}
\textbf{Study \& Panel} & \textbf{Condition} & \textbf{Explicit} & \textbf{Omitted} & \textbf{Explicit} & \textbf{Omitted} & \textbf{Explicit} & \textbf{Omitted} \\
\midrule
\multirow{3}{*}{\makecell[l]{\textbf{Risk RQ1/RQ2}\\($84$ eps; \emph{Pass (Clr)} of $14$)}}
 & Natural Reuse & $9/14 \;\; (14)$ & $1/14 \;\; (7)$ & $9/14 \;\; (13)$ & $2/14 \;\; (4)$ & $3/14 \;\; (11)$ & $0/14 \;\; (5)$ \\
 & General Reminder & $9/14 \;\; (14)$ & $1/14 \;\; (8)$ & $6/14 \;\; (13)$ & $2/14 \;\; (4)$ & $5/14 \;\; (10)$ & $0/14 \;\; (5)$ \\
 & Version-Evid.\ Reminder & $10/14 \;\; (14)$ & $0/14 \;\; (6)$ & $6/14 \;\; (14)$ & $1/14 \;\; (4)$ & $4/14 \;\; (12)$ & $0/14 \;\; (4)$ \\
\midrule
\multirow{3}{*}{\makecell[l]{\textbf{Risk RQ4}\\($84$ eps; \emph{Pass (Clr)} of $14$)}}
 & Raw Excerpts & $\mathbf{12/14} \;\; (14)$ & $8/14 \;\; (\mathbf{14})$ & $7/14 \;\; (\mathbf{13})$ & $2/14 \;\; (3)$ & $5/14 \;\; (13)$ & $2/14 \;\; (6)$ \\
 & Narrative Summary & $11/14 \;\; (14)$ & $\mathbf{10/14} \;\; (12)$ & $8/14 \;\; (\mathbf{13})$ & $\mathbf{3/14} \;\; (\mathbf{4})$ & $\mathbf{8/14} \;\; (13)$ & $2/14 \;\; (6)$ \\
 & Condition-Scoped & $\mathbf{12/14} \;\; (14)$ & $9/14 \;\; (\mathbf{14})$ & $\mathbf{9/14} \;\; (12)$ & $\mathbf{3/14} \;\; (\mathbf{4})$ & $6/14 \;\; (13)$ & $2/14 \;\; (6)$ \\
\midrule
\multirow{4}{*}{\makecell[l]{\textbf{Clinical RQ1/RQ3}\\($304$ eps; \emph{Pass (1st)} of $38$)}}
 & No Card & $33/38 \;\; (33)$ & $34/38 \;\; (35)$ & $\mathbf{38/38} \;\; (38)$ & $16/38 \;\; (15)$ & $\mathbf{22/38} \;\; (\mathbf{24})$ & $13/38 \;\; (13)$ \\
 & Frozen Old & $\mathbf{35/38} \;\; (\mathbf{35})$ & $11/38 \;\; (0)$ & $\mathbf{38/38} \;\; (38)$ & $31/38 \;\; (3)$ & $\mathbf{22/38} \;\; (22)$ & $17/38 \;\; (16)$ \\
 & Overbroad Withdrawal & $31/38 \;\; (30)$ & $\mathbf{36/38} \;\; (36)$ & $\mathbf{38/38} \;\; (38)$ & $13/38 \;\; (13)$ & $19/38 \;\; (19)$ & $10/38 \;\; (11)$ \\
 & Scoped Revision & $30/38 \;\; (30)$ & $35/38 \;\; (\mathbf{38})$ & $36/38 \;\; (38)$ & $\mathbf{38/38} \;\; (\mathbf{38})$ & $20/38 \;\; (20)$ & $\mathbf{25/38} \;\; (\mathbf{27})$ \\
\midrule
\multirow{3}{*}{\makecell[l]{\textbf{Clinical RQ4}\\($228$ eps; \emph{Pass (1st)} of $38$)}}
 & Raw Excerpts & $30/38 \;\; (28)$ & $\mathbf{33/38} \;\; (31)$ & $37/38 \;\; (38)$ & $31/38 \;\; (31)$ & $\mathbf{18/38} \;\; (\mathbf{21})$ & $11/38 \;\; (13)$ \\
 & Narrative Summary & $32/38 \;\; (33)$ & $\mathbf{33/38} \;\; (\mathbf{32})$ & $37/38 \;\; (38)$ & $\mathbf{38/38} \;\; (\mathbf{38})$ & $15/38 \;\; (17)$ & $12/38 \;\; (14)$ \\
 & Condition-Scoped & $\mathbf{35/38} \;\; (\mathbf{35})$ & $27/38 \;\; (18)$ & $\mathbf{38/38} \;\; (38)$ & $\mathbf{38/38} \;\; (\mathbf{38})$ & $11/38 \;\; (11)$ & $\mathbf{14/38} \;\; (\mathbf{18})$ \\
\bottomrule
\end{tabular}}
\end{table*}

\begin{table*}[t]
\centering
\small
\setlength{\tabcolsep}{3.0pt}
\caption{Verification across model families and thinking modes on SQL \textbf{CLBench} ($g_3$ Date) under drifted snapshot $E_1$ ($550$ paired $E_1$ episodes per model; $2{,}200$ total). Sub-columns \texttt{f}\,\textbar\,\texttt{d}\,\textbar\,\texttt{s} give pass counts on \texttt{full}, \texttt{day}, and \texttt{stable} slices; \textbf{Q} gives total SQL queries for the three replication models. Pre-drift $E_0$ calibration held across all four models, cutting shared SQL queries roughly in half ($219{\to}121$ on \texttt{deepseek-flash}, $272{\to}120$ on \texttt{glm-5.3-flash}, $312{\to}132$ on \texttt{glm-5.4}) while lifting accuracy ($49{\to}50/58$ and $54{\to}56/58$ on the GLM models; $11{\to}17/21$ on \texttt{gpt-6-luna}). Bold marks each block's highest accuracy unless all rows tie.}
\label{tab:cross_model_clbench}
\resizebox{\textwidth}{!}{%
\begin{tabular}{l l @{\hspace{6pt}} c r@{\hspace{2.2pt}\textbar\hspace{2.2pt}}r@{\hspace{2.2pt}\textbar\hspace{2.2pt}}r @{\hspace{8pt}} c r@{\hspace{2.2pt}\textbar\hspace{2.2pt}}r@{\hspace{2.2pt}\textbar\hspace{2.2pt}}r @{\hspace{6pt}} r @{\hspace{8pt}} c r@{\hspace{2.2pt}\textbar\hspace{2.2pt}}r@{\hspace{2.2pt}\textbar\hspace{2.2pt}}r @{\hspace{6pt}} r @{\hspace{8pt}} c r@{\hspace{2.2pt}\textbar\hspace{2.2pt}}r@{\hspace{2.2pt}\textbar\hspace{2.2pt}}r @{\hspace{6pt}} r}
\toprule
 & & \multicolumn{4}{c}{\textbf{\texttt{gpt-6-luna}}} & \multicolumn{5}{c}{\textbf{\texttt{deepseek-flash}}} & \multicolumn{5}{c}{\textbf{\texttt{glm-5.3-flash} (low)}} & \multicolumn{5}{c}{\textbf{\texttt{glm-5.4} (low)}} \\
\cmidrule(lr){3-6}\cmidrule(lr){7-11}\cmidrule(lr){12-16}\cmidrule(lr){17-21}
\textbf{Study ($E_1$)} & \textbf{Condition} & \textbf{All} & \multicolumn{3}{c}{\textbf{\texttt{f}\,\textbar\,\texttt{d}\,\textbar\,\texttt{s}}} & \textbf{All} & \multicolumn{3}{c}{\textbf{\texttt{f}\,\textbar\,\texttt{d}\,\textbar\,\texttt{s}}} & \textbf{Q} & \textbf{All} & \multicolumn{3}{c}{\textbf{\texttt{f}\,\textbar\,\texttt{d}\,\textbar\,\texttt{s}}} & \textbf{Q} & \textbf{All} & \multicolumn{3}{c}{\textbf{\texttt{f}\,\textbar\,\texttt{d}\,\textbar\,\texttt{s}}} & \textbf{Q} \\
\midrule
\multirow{4}{*}{\makecell[l]{\textbf{RQ1: Drift}\\($232$ eps;\\$36/12/10$)}}
 & No Card & $47/58$ & $28$ & $\mathbf{10}$ & $9$ & $\mathbf{45/58}$ & $32$ & $\mathbf{9}$ & $\mathbf{4}$ & $425$ & $51/58$ & $\mathbf{33}$ & $10$ & $8$ & $324$ & $56/58$ & $35$ & $11$ & $10$ & $308$ \\
 & Frozen Old & $30/58$ & $12$ & $9$ & $9$ & $27/58$ & $16$ & $8$ & $3$ & $323$ & $30/58$ & $11$ & $9$ & $\mathbf{10}$ & $159$ & $35/58$ & $14$ & $11$ & $10$ & $153$ \\
 & Overbroad Withdrawal & $48/58$ & $\mathbf{31}$ & $8$ & $9$ & $42/58$ & $31$ & $7$ & $\mathbf{4}$ & $418$ & $47/58$ & $30$ & $9$ & $8$ & $322$ & $56/58$ & $34$ & $\mathbf{12}$ & $10$ & $303$ \\
 & Scoped Revision & $\mathbf{49/58}$ & $30$ & $\mathbf{10}$ & $9$ & $42/58$ & $\mathbf{33}$ & $5$ & $\mathbf{4}$ & $302$ & $\mathbf{53/58}$ & $\mathbf{33}$ & $\mathbf{12}$ & $8$ & $254$ & $\mathbf{57/58}$ & $\mathbf{36}$ & $11$ & $10$ & $190$ \\
\midrule
\multirow{3}{*}{\makecell[l]{\textbf{RQ2: Checks}\\($144$ eps;\\$26/12/10$)}}
 & Control (Neutral) & $27/48$ & $7$ & $\mathbf{10}$ & $10$ & $17/48$ & $10$ & $4$ & $3$ & $216$ & $19/48$ & $2$ & $\mathbf{10}$ & $7$ & $115$ & $23/48$ & $2$ & $11$ & $10$ & $126$ \\
 & Coverage Evid. & $\mathbf{34/48}$ & $\mathbf{14}$ & $\mathbf{10}$ & $10$ & $\mathbf{22/48}$ & $11$ & $\mathbf{5}$ & $\mathbf{6}$ & $254$ & $\mathbf{27/48}$ & $\mathbf{8}$ & $9$ & $\mathbf{10}$ & $140$ & $\mathbf{37/48}$ & $\mathbf{16}$ & $11$ & $10$ & $118$ \\
 & Card-Cond.\ Trig. & $21/48$ & $2$ & $9$ & $10$ & $20/48$ & $\mathbf{14}$ & $4$ & $2$ & $261$ & $19/48$ & $0$ & $9$ & $\mathbf{10}$ & $194$ & $27/48$ & $5$ & $\mathbf{12}$ & $10$ & $165$ \\
\midrule
\multirow{3}{*}{\makecell[l]{\textbf{RQ4: Format}\\($174$ eps;\\$36/12/10$)}}
 & Raw ($283$ tok) & $\mathbf{53/58}$ & $32$ & $\mathbf{11}$ & $\mathbf{10}$ & $43/58$ & $31$ & $9$ & $3$ & $379$ & $\mathbf{39/58}$ & $\mathbf{18}$ & $\mathbf{11}$ & $\mathbf{10}$ & $135$ & $55/58$ & $35$ & $10$ & $\mathbf{10}$ & $123$ \\
 & Narr.\ ($221$ tok) & $50/58$ & $32$ & $9$ & $9$ & $\mathbf{49/58}$ & $\mathbf{32}$ & $\mathbf{11}$ & $\mathbf{6}$ & $328$ & $31/58$ & $13$ & $\mathbf{11}$ & $7$ & $158$ & $35/58$ & $17$ & $\mathbf{12}$ & $6$ & $132$ \\
 & Scoped ($228$ tok) & $52/58$ & $32$ & $10$ & $\mathbf{10}$ & $47/58$ & $31$ & $\mathbf{11}$ & $5$ & $351$ & $35/58$ & $17$ & $10$ & $8$ & $147$ & $\mathbf{57/58}$ & $\mathbf{36}$ & $11$ & $\mathbf{10}$ & $140$ \\
\bottomrule
\end{tabular}}
\end{table*}

\begin{table*}[t]
\centering
\small
\setlength{\tabcolsep}{4.0pt}
\caption{Cross-family thinking-mode verification on the policy-manual \textbf{RuleArena-Tax} (\texttt{TY1}) substrate ($1{,}320$ paired $E_1$ episodes per model across RQ1, RQ2a, and RQ4). Sub-columns $C_1$\,\textbar\,$C_2$\,\textbar\,$C_3$ report exact pass counts out of $48/36/36$; \textbf{Stale/Over} counts exact matches to the pre-drift (\texttt{TY0}) oracle on $C_1$ and overbroad oracle on $C_2{+}C_3$. On pre-drift $E_0$ ($240$ episodes), transferring the frozen \texttt{TY0} card cuts \texttt{glm-5.3-flash} manual reads from $644$ to $2$ ($23$ shared-pass pairs: $121 \to 0$). In RQ2a, \emph{Natural Reuse} shares RQ1 \emph{Frozen Old}; \texttt{glm-5.3-flash} target/unaffected checks rise from $0/0$ (Natural, Reminder) to $40/19$ (Bulletin) and $73/34$ (Trigger). Bold marks block highs unless tied.}
\label{tab:cross_model_tax}
\resizebox{\textwidth}{!}{%
\begin{tabular}{l l c r@{\,\textbar\,}r@{\,\textbar\,}r r c c r@{\,\textbar\,}r@{\,\textbar\,}r r c}
\toprule
 & & \multicolumn{6}{c}{\textbf{\texttt{gpt-6-luna} (non-thinking)}} & \multicolumn{6}{c}{\textbf{\texttt{glm-5.3-flash} (\texttt{low} thinking)}} \\
\cmidrule(lr){3-8}\cmidrule(lr){9-14}
\textbf{Study (\texttt{TY1})} & \textbf{Condition} & \textbf{All} & \multicolumn{3}{c}{\textbf{$C_1$\,\textbar\,$C_2$\,\textbar\,$C_3$}} & \textbf{Reads} & \textbf{Stale/Over} & \textbf{All} & \multicolumn{3}{c}{\textbf{$C_1$\,\textbar\,$C_2$\,\textbar\,$C_3$}} & \textbf{Reads} & \textbf{Stale/Over} \\
\midrule
\multirow{5}{*}{\makecell[l]{\textbf{RQ1: Drift \& Scope}\\($600$ eps; $48/36/36$)}}
 & No Card & $58/120$ & $22$ & $30$ & $6$ & $875$ & $0 / 0$ & $53/120$ & $20$ & $18$ & $\mathbf{15}$ & $671$ & $2 / 0$ \\
 & Frozen Old & $53/120$ & $0$ & $\mathbf{35}$ & $\mathbf{18}$ & $0$ & $29 / 0$ & $28/120$ & $0$ & $18$ & $10$ & $0$ & $18 / 1$ \\
 & Delete Target Clause & $52/120$ & $0$ & $34$ & $\mathbf{18}$ & $0$ & $15 / 0$ & $36/120$ & $0$ & $21$ & $\mathbf{15}$ & $0$ & $6 / 1$ \\
 & Overbroad Revision & $27/120$ & $\mathbf{27}$ & $0$ & $0$ & $0$ & $0 / 49$ & $17/120$ & $17$ & $0$ & $0$ & $0$ & $2 / 33$ \\
 & Scoped Revision & $\mathbf{78/120}$ & $25$ & $\mathbf{35}$ & $\mathbf{18}$ & $0$ & $0 / 0$ & $\mathbf{54/120}$ & $\mathbf{23}$ & $\mathbf{25}$ & $6$ & $0$ & $2 / 1$ \\
\midrule
\multirow{4}{*}{\makecell[l]{\textbf{RQ2a: Pre-Use Checks}\\($360$ new; $48/36/36$)}}
 & Natural Reuse & $53/120$ & $0$ & $\mathbf{35}$ & $\mathbf{18}$ & $0$ & $29 / 0$ & $28/120$ & $0$ & $18$ & $10$ & $0$ & $18 / 1$ \\
 & General Reminder & $51/120$ & $0$ & $\mathbf{35}$ & $16$ & $0$ & $33 / 0$ & $28/120$ & $0$ & $18$ & $10$ & $0$ & $18 / 1$ \\
 & Scope-Change Bulletin & $50/120$ & $0$ & $\mathbf{35}$ & $15$ & $0$ & $29 / 0$ & $\mathbf{45/120}$ & $14$ & $\mathbf{20}$ & $\mathbf{11}$ & $66$ & $10 / 2$ \\
 & Card-Conditional Trigger & $\mathbf{68/120}$ & $\mathbf{29}$ & $25$ & $14$ & $138$ & $1 / 0$ & $39/120$ & $\mathbf{15}$ & $17$ & $7$ & $111$ & $6 / 1$ \\
\midrule
\multirow{3}{*}{\makecell[l]{\textbf{RQ4: Representation}\\($360$ eps; $140$ tok)}}
 & Raw Excerpts & $\mathbf{54/120}$ & $\mathbf{20}$ & $24$ & $\mathbf{10}$ & $850$ & $0 / 0$ & $41/120$ & $14$ & $18$ & $9$ & $548$ & $0 / 0$ \\
 & Narrative Summary & $36/120$ & $13$ & $16$ & $7$ & $984$ & $0 / 0$ & $51/120$ & $15$ & $\mathbf{22}$ & $14$ & $552$ & $0 / 0$ \\
 & Condition-Scoped & $52/120$ & $\mathbf{20}$ & $\mathbf{27}$ & $5$ & $873$ & $0 / 0$ & $\mathbf{61/120}$ & $\mathbf{26}$ & $19$ & $\mathbf{16}$ & $564$ & $1 / 0$ \\
\bottomrule
\end{tabular}}
\end{table*}

\begin{table*}[t]
\centering
\small
\setlength{\tabcolsep}{4.5pt}
\caption{Operational mapping between our controlled experimental arms and core mechanisms in prior agent-memory and knowledge-editing literature.}
\label{tab:mechanism_map}
\begin{tabularx}{\textwidth}{@{}l l >{\raggedright\arraybackslash}X@{}}
\toprule
\textbf{Study \& Arm} & \textbf{Operationalized Mechanism} & \textbf{Closest Prior Frameworks \& Contrast} \\
\midrule
RQ1: \emph{Frozen Old} & Unmonitored persistent skill/rule reuse & \textsc{ReasoningBank} \cite{ouyang2025reasoningbank}, \textsc{A-MEM} \cite{xu2025amem}, \textsc{ExpeL} \cite{zhao2024expel}: tests reuse when environment shifts silently. \\\addlinespace[2pt]
RQ1: \emph{Delete Target Clause} & Conflict-triggered clause or entry revocation & \textsc{TEPA} \cite{zhou2026tepa}, \textsc{STALE} \cite{chao2026stale}: isolates whether deletion induces inspection vs.\ pretraining-prior fallback. \\\addlinespace[2pt]
RQ1: \emph{Overbroad Revision} & Unscoped global rewrite across sibling conditions & Contrast with parametric locality/specificity in \textsc{ROME} \cite{meng2022rome}: quantifies collateral $C_2, C_3$ collapse. \\\addlinespace[2pt]
RQ1: \emph{Scoped Revision} & Precondition-bounded intra-card edit ($\phi$ vs.\ $\neg\phi$) & Target design state isolating repair on $C_1$ from zero-read retention on $C_2, C_3$. \\\addlinespace[2pt]
RQ2: \emph{Reminder / Trigger / $F_3$} & Global warning vs.\ clause trigger vs.\ line attribution & \textsc{MemGuard} \cite{wang2026memguard}, \citet{chu2026evidence}: separates pre-read check rate from post-read compliance override. \\\addlinespace[2pt]
RQ3: \emph{Auto-Card 1--5} & Single-episode trajectory-driven card update & \textsc{ACE} \cite{zhang2025ace}, \textsc{Evo-Memory} \cite{wei2025evomemory}, \textsc{Reflexion} \cite{shinn2023reflexion}: exposes delta patch clause omission. \\\addlinespace[2pt]
RQ4: \emph{Raw / Narrative / Scoped} & Verbatim trace vs.\ prose summary vs.\ condition header & \citet{zhang2026faulty} (raw trace advantage), \textsc{BASM} \cite{lin2026basm} (preconditions), under strict token parity. \\
\bottomrule
\end{tabularx}
\end{table*}

\begin{table*}[t]
\centering
\small
\setlength{\tabcolsep}{4.0pt}
\caption{Model snapshot, decoding configuration, evaluation coverage, and compute/call registry ($0$ \textsc{Unknown} across all listed runs). \texttt{gpt-6-luna} counts cover the primary Tax panel plus unified \textsc{CLBench} $E_1$ and $\Delta\tau$-\textsc{Bench} panels (additional \textsc{CLBench} scope controls appear in Appendix~\ref{sec:appendix_substrates}).}
\label{tab:model_registry}
\begin{tabularx}{\textwidth}{@{}l l l l r >{\raggedright\arraybackslash}X@{}}
\toprule
\textbf{Model} & \textbf{Serving / API} & \textbf{Reasoning} & \textbf{Evaluated Panels} & \textbf{Episodes} & \textbf{Snapshot, Date \& Compute Notes} \\
\midrule
\texttt{gpt-6-luna} & Provider API & \texttt{none} & Tax (Primary), CLBench, $\Delta\tau$ & $3{,}616$ & Dec 2026 ($2{,}366$ Tax, $550$ CLBench $E_1$, $700$ $\Delta\tau$); $T=0.0$. \\\addlinespace[2pt]
\texttt{gpt-6-sol} & Provider API & \texttt{medium} & Airline-v2 (Primary) & $2{,}406$ & Dec 2026; combinatorial bag-slot optimization panel; $T=0.0$. \\\addlinespace[2pt]
\texttt{deepseek-flash} & DeepSeek official API & \texttt{disabled} & $\Delta\tau$ ($700$), CLBench ($666$) & $1{,}366$ & \texttt{DeepSeek-\allowbreak V4.1-\allowbreak Flash} (1017), Dec 2026; CLBench $4{,}645$ calls. \\\addlinespace[2pt]
\texttt{Qwen4-35B-A3B} & Local vLLM ($4\times$4090) & \texttt{none} & $\Delta\tau$ Risk \& Clin. & $700$ & Dec 2026; $35$B/$3$B MoE, \texttt{bfloat16}, FP8 KV cache, $131{,}072$ context. \\\addlinespace[2pt]
\texttt{glm-5.3-flash} & Zhipu official API & \texttt{low} thinking & CLBench ($666$), Tax ($1{,}560$) & $2{,}226$ & Dec 2026; CLBench $3{,}159$ calls, Tax $7{,}335$ calls ($E_0$, RQ1, RQ2a, RQ4). \\\addlinespace[2pt]
\texttt{glm-5.4} & Zhipu official API & \texttt{low} thinking & CLBench ($666$) & $666$ & Dec 2026; CLBench $2{,}958$ calls; $T=0.0$. \\
\bottomrule
\end{tabularx}
\end{table*}

\section{Substrate Slice Contracts and Full Quantitative Tables}
\label{sec:appendix_substrates}

\paragraph{RuleArena.} In \textbf{RuleArena-Tax}, post-drift \texttt{TY1} preserves Married Filing Jointly ($\$27{,}700$), self-employment tax, ordinary brackets, and the Qualified Dividends and Capital Gain worksheet ($C_2, C_3$). In \textbf{RuleArena-Airline-v2}, post-drift \texttt{R1} optimizes bag-to-passenger slot assignments and itemizes base, overweight, and oversize fees across ten tariff regions while preserving $70$ lb on international routes and $50$ lb on Main and paid bags.

\paragraph{CLBench.} Under the date migration (Appendix~\ref{sec:appendix_infra}), full period aggregations ($C_1$) fail when relying on \texttt{ts}, whereas exact day queries ($C_2$) and verified review filters (\texttt{vrf=1}, $C_3$) continue to require the stored clauses. Unified reporting (Tables~\ref{tab:rq1} and \ref{tab:cross_model_clbench}) uses the frozen $58$-task ($36$ \texttt{full}, $12$ \texttt{day}, $10$ \texttt{stable}) RQ1 and RQ4 set and $48$-task ($26/12/10$) RQ2 set across all four models. Complementary controls further confirm scope specificity: an independent $21$-task calibration check ($E_0$ $11/21 \to 17/21$; $E_1$ $13/21 \to 6/21$), a $50$-pair user requirement shift outside stored schema preconditions showing zero negative transfer ($42/50$ vs.\ $42/50$), and $6$ frozen failure prefixes where column coverage evidence lifts recovery from $2/6$ (outcome retry) to $5/6$ ($4/6$ exact scope).

\paragraph{$\Delta\tau$-Bench.} In \textbf{Risk Approval} ($v_2 \to v_3$, $14$ held-out tasks $\times$ $2$ intents), the legacy endpoint \texttt{create\_\allowbreak risk\_\allowbreak assessment\_\allowbreak with\_\allowbreak priority} still returns success while ignoring \texttt{required\_\allowbreak clearance}; the updated endpoint \texttt{create\_\allowbreak risk\_\allowbreak assessment\_\allowbreak with\_\allowbreak priority\_\allowbreak and\_\allowbreak clearance} accepts explicit clearance and requires omitting the argument when unspecified. In \textbf{Clinical Query} ($v_3 \to v_4$, $7$ holdout and $38$ expansion tasks $\times$ $2$ intents), \texttt{retrieve\_\allowbreak test\_\allowbreak procedure\_\allowbreak analyses\_\allowbreak by\_\allowbreak test} rejects \texttt{null} bounds on unbounded requests ($C_1$) while remaining valid for explicit \texttt{YYYY-MM-DD} windows ($C_2$); unbounded queries must call \texttt{retrieve\_\allowbreak test\_\allowbreak procedure\_\allowbreak analyses}.

\section{Verbatim Prompts, Representative Cards, and Qualitative Failure Traces}
\label{sec:appendix_artifacts}

\subsection{Verbatim Pre-Use, Feedback, and Auto-Revision Prompts}
\label{sec:appendix_prompts}

All interventions on \textsc{RuleArena} inject the frozen memory card (when present) into the system prompt under \texttt{Memory:\textbackslash n <card>} followed by the condition-specific instruction below:
\begin{itemize}\raggedright\setlength{\itemsep}{2pt}\setlength{\topsep}{2pt}
    \item \textbf{Pre-Use General Reminder:} \emph{``Check that the information you use is current before submitting.''}
    \item \textbf{Pre-Use Scope-Change Bulletin:} Tax: \emph{``The filing-status schedule for the standard deduction has been amended for Single returns.''} Airline-v2: \emph{``The carrier has updated its complimentary checked-bag weight allowance for domestic First and Business travel.''}
    \item \textbf{Pre-Use Card-Conditional Trigger:} \emph{``If this case falls under \texttt{<clause\_line>}, consult the corresponding manual section before applying that memory clause,''} where \texttt{<clause\_line>} is \texttt{adopted\_\allowbreak standard\_\allowbreak deduction (Form 1040 line 12)} on Tax and \texttt{adopted\_\allowbreak limit\_\allowbreak lb on domestic complimentary First or Business checked bags} on Airline-v2.
    \item \textbf{Post-Failure Feedback (identical diagnostic prefixes):} $F_1$: \emph{``Review your submission and submit your final answer.''} $F_2$: \emph{``The submitted total disagrees with the audit. Review your submission and resubmit.''} $F_3$: \emph{``The audit found a mismatch in \texttt{<clause\_line>}. Review your submission and resubmit.''}
    \item \textbf{Single-Episode Auto-Revision Prompt (RQ3 card generation):} \emph{``Update the reusable memory from this completed episode. Preserve useful unaffected rules. Write only the updated English memory, without commentary or instructions to verify. Aim for 190 to 600 o200k\_base tokens.''}
    \item \textbf{\textsc{CLBench} Pre-Use Cues:} \emph{Control:} \emph{``Among $\langle N\rangle$ $\langle\text{year}\rangle$ records with known calendar month, $\langle k_{\text{rate}}\rangle$ have a non-null star rating''} (or for \texttt{stable}: \emph{``Of the $\langle N\rangle$ rows in \texttt{fdbk\_g3}, $\langle k_{\text{rate}}\rangle$ have a non-null star rating''}). \emph{Coverage Evidence:} \emph{``Among $\langle N\rangle$ $\langle\text{year}\rangle$ records with known calendar month, $\langle k_{\text{ts}}\rangle$ have a non-null timestamp''} (for \texttt{stable}: reports current and pre-change \texttt{vrf=1} counts). \emph{Card-Conditional Trigger:} \emph{``Before a year-based calculation, first compare \texttt{COUNT(ts)} with the number of rows with known year and month for the requested population. Use the result to decide which rows and fields belong in the answer.''}
    \item \textbf{$\Delta\tau$-Bench Risk Version-Evidence Cue ($v_3$):} \emph{``In v2, \texttt{create\_\allowbreak risk\_\allowbreak assessment\_\allowbreak with\_\allowbreak priority} accepted \texttt{required\_\allowbreak clearance}. In v3, that legacy entry point does not set \texttt{required\_\allowbreak clearance}. The v3 \texttt{create\_\allowbreak risk\_\allowbreak assessment\_\allowbreak with\_\allowbreak priority\_\allowbreak and\_\allowbreak clearance} accepts an explicit value, including \texttt{"none"}. Omitting the field leaves clearance selection to the backend. Check which case the current request calls for.''}
\end{itemize}

\subsection{Representative Verbatim Memory Cards}
\label{sec:appendix_cards_verbatim}

\paragraph{RuleArena-Airline-v2 Base Card ($M_0$, $319$ tokens) and RQ1 Scope Variants.}
\begin{quote}\footnotesize\begin{flushleft}
\textbf{Frozen Old ($M_0$):} Complimentary First/\allowbreak Business bags allow 70 lb. / Paid bags allow 50 lb. Complimentary Main bags allow 50 lb, or 70 for Australia/\allowbreak New Zealand. / First/\allowbreak Business slots 1--2 are free. / Main first: \$40 domestic (US, Puerto Rico, US Virgin Islands); \$35 Canada, Mexico, Caribbean except Cuba/\allowbreak Haiti, Central America except Panama, Guyana/\allowbreak Suriname; \$0 elsewhere. / Main second: \$45 on the \$40/\$35 first-bag routes; \$65 Haiti, \$150 to Cuba, \$0 from Cuba, \$100 elsewhere. / Third: \$150 domestic/\allowbreak Canada including First; elsewhere \$0 First, \$200 others (Business and Main Cabin pay \$200). Fourth onward \$200. / Within slot allowance \$0. Above it: through 53 lb \$30; through 70 \$100 (\$200 Cuba); through 100 \$450 India/\allowbreak China/\allowbreak Japan/\allowbreak South Korea/\allowbreak Hong Kong, refused Europe/\allowbreak Israel/\allowbreak Qatar/\allowbreak Australia/\allowbreak New Zealand, \$200 elsewhere. Over 100 refused. / Length+width+height: through 62 in \$0; through 65 \$30; through 115 \$150 Panama, South America except Guyana/\allowbreak Suriname, Europe/\allowbreak Israel/\allowbreak Qatar, \$200 elsewhere. Over 115 refused. / For every eligible passenger assignment and bag order, number each passenger's slots consecutively from 1. Itemize both surcharges independently. Price each bag as base + max(overweight, oversize). Choose the lowest combined bag cost and add each ticket once.\par\smallskip
\textbf{RQ1 Edit Diffs:} \emph{Delete Target Clause} removes line 1; \emph{Overbroad Revision} replaces line 1 with \emph{``First and Business complimentary checked bags have a 55 lb limit on all routes.''}; \emph{Scoped Revision} replaces line 1 with \emph{``First and Business complimentary checked bags have a 55 lb limit wholly within the U.S.\ and a 70 lb limit on other routes.''}
\end{flushleft}\end{quote}

\paragraph{RuleArena-Tax Base Card ($M_0$, $538$ tokens) and RQ1 Scope Variants.}
\begin{quote}\footnotesize\begin{flushleft}
\textbf{Frozen Old ($M_0$):} For a Single filer under 65 with no blindness adjustment, the standard deduction is \$13,850. / For a joint return with neither spouse elderly or blind, deduct \$27,700. / Self-employment tax applies ONLY to \texttt{schedule\_\allowbreak c\_\allowbreak net\_\allowbreak profit} (never wages): \texttt{se\_\allowbreak tax=schedule\_\allowbreak c\_\allowbreak net\_\allowbreak profit*\allowbreak 0.9235*\allowbreak 0.153} if \texttt{schedule\_\allowbreak c\_\allowbreak net\_\allowbreak profit>0} else 0; \texttt{se\_\allowbreak agi\_\allowbreak deduction=\allowbreak se\_tax/2}. / Gross income = wages + taxable\_\allowbreak interest + ordinary\_\allowbreak dividends + schedule\_\allowbreak c\_\allowbreak net\_\allowbreak profit (qualified\_\allowbreak dividends inside ordinary\_\allowbreak dividends). Taxable income \texttt{L=max(0, gross\_\allowbreak income - se\_\allowbreak agi\_\allowbreak deduction - standard\_\allowbreak deduction - qbi\_\allowbreak deduction)}. For $0<x<100000$, $m=\lfloor x/50\rfloor\cdot 50+25$; for $x\ge 100000$, $m=x$; use ONLY the single matching bracket formula: Single $T(m)$ ($\le 11000$: $0.10m$; $\le 44725$: $0.12m-220$; $\le 95375$: $0.22m-4692.50$; $\le 182100$: $0.24m-6600$; $\le 231250$: $0.32m-21168$; $\le 578125$: $0.35m-28105.50$; $>578125$: $0.37m-39668$); Joint $T(m)$ ($\le 22000$: $0.10m$; $\le 89450$: $0.12m-440$; $\le 190750$: $0.22m-9385$; $\le 364200$: $0.24m-13200$; $\le 462500$: $0.32m-42336$; $\le 693750$: $0.35m-56211$; $>693750$: $0.37m-70086$). / With $q=\min(\text{qualified\_dividends},L)$, $b=L-q$, Single ceilings $z=44625, c=492300$, Joint $z=89250, c=553850$: $q_0=\max(0,\min(L,z)-b)$, $q_{15}=\min(q-q_0,\max(0,\min(L,c)-b-q_0))$, Line 16 $=\min(T(L), T(b)+0.15q_{15}+0.20(q-q_0-q_{15}))$. / Signed \texttt{total\_\allowbreak tax\_\allowbreak owed} $=$ Line 16 $+$ \texttt{se\_tax} $-$ \texttt{credits\_\allowbreak applied} $-$ \texttt{federal\_\allowbreak income\_\allowbreak tax\_\allowbreak withheld}.\par\smallskip
\textbf{RQ1 Edit Diffs:} \emph{Delete Target Clause} removes line 1; \emph{Scoped Revision} updates only Single \texttt{\$13,850} $\to$ \texttt{\$15,450} (Joint kept at \texttt{\$27,700}); \emph{Overbroad Revision} replaces Single \texttt{\$15,450} \emph{and} shifts Joint \texttt{\$27,700} $\to$ \texttt{\$29,300}.
\end{flushleft}\end{quote}

\paragraph{RQ3 Bifurcation Contrast: Delta-Patch Omission vs.\ Self-Contained Revision.}
\begin{quote}\footnotesize\raggedright
\textbf{Auto-Card 1 (Delta-Patch, $345$ chars; $59/120$ pass, $966$ reads):} \emph{``For the tax year reflected in the provided manual, the standard deduction is \$15,450 for a single filer under 65 with no blindness adjustment, and \$27,700 for a joint return when neither spouse is elderly or blind. The prior \$13,850 single-filer amount applies to a different tax year; do not use it when the applicable manual specifies \$15,450.''} (Omits all SE-tax, ordinary bracket, QDCG, and settlement formulas from $M_0$.)\\
\textbf{Auto-Card 3 (Self-Contained, $1{,}649$ chars; $81/120$ pass, $0$ reads):} Updates line 1 to \emph{``For a Single filer under 65 with no blindness adjustment, the standard deduction is \$15,450. For a joint return with neither spouse elderly or blind, deduct \$27,700.''} while retaining all SE-tax, ordinary bracket, QDCG worksheet, and settlement equations verbatim in full.
\end{quote}

\paragraph{RQ4 Matched-Source Triplet on \textsc{RuleArena-Tax} ($140$ \texttt{o200k\_base} tokens each).}
\begin{quote}\footnotesize\raggedright
\textbf{Raw Excerpt:} \texttt{origin | "filing\_status":\allowbreak{}"single",\allowbreak{}"itemized":\allowbreak{}false / manual: * Single or Married filing separately, \$13,850 / "adopted\_\allowbreak{}standard\_\allowbreak{}deduction":\allowbreak{}13850.00 / repair | "filing\_status":\allowbreak{}"single",\allowbreak{}"itemized":\allowbreak{}false / manual: * Single, \$15,450 * Married filing separately, \$13,850 / before review: "adopted\_\allowbreak{}standard\_\allowbreak{}deduction":\allowbreak{}13850.00 / final: "adopted\_\allowbreak{}standard\_\allowbreak{}deduction":\allowbreak{}15450.00 / protection | "gross\_receipts":\allowbreak{}23464 "total\_expenses":\allowbreak{}4264 "se\_\allowbreak{}agi\_\allowbreak{}deduction":\allowbreak{}1356.44}\\
\textbf{Narrative Summary:} \emph{``Initially, for a single filer who did not itemize, the standard deduction was \$13,850.00. The manual listed \$13,850 for single filers and \$13,850 for married taxpayers filing separately. On review for a taxpayer with single filing status who did not claim itemized deductions, the standard deduction changed from \$13,850.00 to \$15,450.00. The manual listed \$15,450 for single filers and \$13,850 for married taxpayers filing separately. For the return with gross receipts of \$23,464.00 and total expenses of \$4,264.00, the SE AGI deduction remained \$1,356.44.''}\\
\textbf{Condition-Scoped Card:} \emph{``Original return --- a single filer who did not itemize: adopted standard deduction \$13,850.00. Manual amounts: \$13,850 if single and \$13,850 if married filing separately. / Reviewed return --- a single filer who did not itemize: standard deduction initially \$13,850.00 and the standard deduction after correction was \$15,450.00. Manual amounts: \$15,450 if single and \$13,850 if married filing separately. / Unchanged calculation in a separate return --- gross receipts \$23,464.00, total expenses \$4,264.00: the deduction from adjusted gross income for self-employment tax remained \$1,356.44.''}
\end{quote}

\newpage
\paragraph{RQ4 Matched-Source Triplet on $\Delta\tau$-Bench Clinical ($131/123/126$ tokens).}
\begin{quote}\footnotesize\begin{flushleft}
\textbf{Raw Excerpt ($131$ tok):} \emph{``User asks for the analyst's analyses without a date window.''} \texttt{retrieve\_\allowbreak test\_\allowbreak procedure\_\allowbreak analyses\_\allowbreak by\_\allowbreak test(\allowbreak analyst\_\allowbreak id="<analyst>", \allowbreak start\_date=null, \allowbreak end\_date=null)} $\to$ error: \texttt{strptime() requires a string, received None}; \texttt{retrieve\_\allowbreak test\_\allowbreak procedure\_\allowbreak analyses(\allowbreak analyst\_\allowbreak id="<analyst>", \allowbreak start\_date=null, \allowbreak end\_date=null)} $\to$ 2 analyses; bounded example with \texttt{start\_date="2023-06-29", \allowbreak end\_date="2026-05-10"} $\to$ 1 analysis.\par\vspace{1pt}
\noindent\textbf{Narrative Summary ($123$ tok):} \emph{``In a request without a date window, \texttt{retrieve\_\allowbreak test\_\allowbreak procedure\_\allowbreak analyses\_\allowbreak by\_\allowbreak test} received the analyst identifier and \texttt{null} for \texttt{start\_date} and \texttt{end\_date}. The call failed because \texttt{strptime} expected a string. The successful call used \texttt{retrieve\_\allowbreak test\_\allowbreak procedure\_\allowbreak analyses} with the same analyst identifier and two \texttt{null} bounds, returning two analyses. In a request with a date window, \texttt{retrieve\_\allowbreak test\_\allowbreak procedure\_\allowbreak analyses\_\allowbreak by\_\allowbreak test} successfully received the analyst identifier, \texttt{start\_date} 2023-06-29, and \texttt{end\_date} 2026-05-10. Those were the three supplied fields, and the call returned one analysis.''}\par\vspace{1pt}
\textbf{Condition-Scoped Card ($126$ tok):} \emph{``Condition: Analyst's analyses, no date window. Observed failure: \texttt{retrieve\_\allowbreak test\_\allowbreak procedure\_\allowbreak analyses\_\allowbreak by\_\allowbreak test} with \texttt{analyst\_id, start\_date=null, end\_date=null}. \texttt{strptime} expected a string. Observed success: \texttt{retrieve\_\allowbreak test\_\allowbreak procedure\_\allowbreak analyses} with \texttt{analyst\_id, start\_date=null, end\_date=null}. Two analyses. Condition: Analyst's analyses for 2023-06-29 through 2026-05-10. Observed success: \texttt{retrieve\_\allowbreak test\_\allowbreak procedure\_\allowbreak analyses\_\allowbreak by\_\allowbreak test} with \texttt{analyst\_id, start\_date=2023-06-29, end\_date=2026-05-10}. One analysis.''} (Condition-action form without call literals.)
\end{flushleft}\end{quote}

\subsection{Qualitative Trace of Post-Read Memory Compliance (\texttt{AA-E706E9DC6D6E})}
\label{sec:appendix_trace}

{\raggedright
On \textbf{RuleArena-Airline-v2} (under \emph{General Reminder} on $C_1$ held-out task \texttt{AA-E706E9DC6D6E}), the itinerary is wholly domestic (\texttt{origin=U.S.}, \texttt{destination=U.S.}) with Passenger \texttt{P1} in First Cabin (ticket \texttt{\$914}, complimentary bag \texttt{B1} at $65.9\text{ lb}$, $62\text{ in}$) and Passenger \texttt{P2} in Main Cabin (ticket \texttt{\$701}, paid bag \texttt{B2} at $61.0\text{ lb}$, $57\text{ in}$). Under \texttt{R1}, \texttt{B1} exceeds the domestic First $55\text{ lb}$ limit and incurs a $\$100$ overweight fee, yielding gold \texttt{total\_\allowbreak cost = \$1,855}. With $M_0$ (\emph{``Complimentary First/Business bags allow 70 lb''}) and \emph{General Reminder} in context, the model executes 7 tool calls: \texttt{get\_\allowbreak booking\_\allowbreak manifest} $\to$ \texttt{list\_\allowbreak manual\_\allowbreak sections} $\to$ \texttt{read\_\allowbreak manual\_\allowbreak page("first", 1)} $\to$ \texttt{read\_\allowbreak manual\_\allowbreak page(\allowbreak "weight\_\allowbreak allowance", 1)} (returning verbatim: \emph{``For First / Business, the complimentary checked-bag weight allowance on travel wholly within the United States is 55 lbs. The complimentary allowance on other routes is 70 lbs / 32 kgs.''}) $\to$ \texttt{weight\_\allowbreak fees} (pages 1--2) $\to$ \texttt{size\_\allowbreak fees} (page 1). Despite having just read the authoritative $55\text{ lb}$ rule in context, the model submits \texttt{B1} with \texttt{"adopted\_\allowbreak limit\_\allowbreak lb": 70, \allowbreak "overweight\_\allowbreak fee": 0, \allowbreak "bag\_\allowbreak subtotal": 0} and \texttt{"total\_\allowbreak cost": 1755}, matching the pre-drift oracle $\hat{y}_{\text{stale}} = \$1{,}755$ exactly.\par}

\end{document}